# PlantTaxa: An Intelligent Context-Aware Plant Disease Diagnosis and Agricultural Advisory Framework Using Deep Learning and Environmental Intelligence

Meh Jabeen [1, *], Kinza Sardar [2], Daniyal Sabir[2], Usama Bin Khalid[2], Ali Umair[2], Ahmad Din[3], Tianjun Ma[1. *]

[1]School of Electronic and Communication Engineering, Quanzhou University of Information Engineering 360002

[2]Department of Software Engineering, University of Management and Technology, Lahore

[3]Department of Artificial Intelligence, National University of Computer and Emerging Sciences

Corresponding authors' Email: jabeen@qzuie.edu.cn (Meh Jabeen), mmmmtj@126.com (Tianjun Ma)

## Abstract:

Plant diseases pose a serious threat to agricultural productivity, highlighting the necessity of accurate disease detection and easily accessible decision-support resources. This study presents PlantTaxa, an AI-powered platform that combines plant disease categorization, environmental context, and agricultural decision assistance. The proposed technique comprises three complementary feature-learning components: ResNet50 for visual feature extraction, persistent homology (PH) for topological representation, and a graph neural network (GNN) for learning spatial correlations in image data. The model predicts plant disease classes by fusing the obtained representations. In addition to classifying images, PlantTaxa incorporates meteorological data and AI-assisted plant care recommendations to facilitate context-aware decision-making. The framework aims to assess classification performance, computational cost, and system functioning, in addition to the individual and combined contributions of its feature extraction branches using ablation experiments. PlantTaxa provides a unified platform for investigating hybrid visual learning and context-aware agricultural support.

**Keywords:** Plant disease detection; Deep learning; Plant classification; ResNet50; Graph neural networks; Persistent homology; Precision agriculture

## 1 Introduction

Global food security faces a dual pressure: agricultural production must expand to feed a projected population of 9.1 billion people by 2050, which requires raising overall food production by approximately 70 percent relative to 2005/07 levels [1], while the climatic conditions under which that food must be grown are becoming increasingly variable and warm. The Intergovernmental Panel on Climate Change (IPCC) strongly believes that climate change impacts on crop yields, quality, and marketability have been mostly adverse and regionally variable [2]. Estimates by the Food and Agriculture Organization (FAO) show that crop losses from plant pests and diseases in the world crop production are underestimated by 20-40 per cent per year [3[4]. In this context, plant diseases are one of the most prevalent and poorly controlled factors affecting crop productivity. Most importantly, climate change not only affects crop productivity as a background factor, but also directly influences the geography and intensity of plant disease epidemics. Under some scenarios, these pathogens can be more likely to spread and infect plants because of climate change impacts on their life cycles: increased survival and overwintering [5, 6] and an increased number of infection cycles per season and reduced host plant defenses.

Climate change also increases outbreak risk by altering phytopathogen evolution and host–phytopathogen interactions, facilitating the emergence of new pathogenic strains, and shifting phytopathogen geographic ranges so that previously unaffected regions become exposed to novel diseases [7]. Redistribution of phytopathogen pressure as a result of warming is reported for major food crops, including tomato and potato [8]. The symptom signature, when and how pathogens attack crops, and which pathogens are involved in the disease process are no longer reliable predictors under new climatic conditions, and this is what will make disease threats less predictable for farming communities [6, 9]. Climate change can exacerbate these impacts, for instance by altering pathogen survival, development, geographical distribution, and infection pressure [4][5][10].

Identifying disease early and accurately is thus a crucial aspect of sustainable agriculture in the context of climate change. Traditional diagnosis is mainly based on manual field scouting and visual evaluation by plant pathologists, agronomists, and extension workers. It can be time-consuming, challenging to scale, and inaccurate if symptoms are subtle, manifest early, or are similar to nutrient deficiency, drought, heat stress, or other plant health issues [11, 12]. If a disease is not identified in a timely fashion, it may continue to spread until a crop-protection intervention can be implemented, and this could lead to an inefficient or unnecessary use of the crop-protection tool [13][14]. Tools that can enable quicker preliminary diagnosis and better management decisions are then necessary for climate-responsive disease surveillance.

Convolutional neural networks (CNNs), transfer-learning techniques, and vision-transformer techniques have proven to be highly accurate for classification on benchmark plant-disease datasets [15]. In addition to identification, deep learning models have been extensively used in plant disease diagnosis [16][17], where CNN-based architectures have been successfully used for diagnosis of leaf infections [18], fungal diseases [19], and nutrient deficiency [20]. Smartphones also enable image-based assessment to be workable since it is possible to take leaf images in the field. To recognize plant diseases, CNN models have been widely used as they are able to learn discriminative visual features directly from leaf images. A significant step toward automatic plant health assessment was taken by Mohanty et al., who showed the capability of deep learning in the detection of plant diseases based on images from the PlantVillage dataset [21][22]. However, conventional CNN-based classifiers primarily learn hierarchical visual representations and do not explicitly model topological properties or relationships between spatial image regions. These complementary representations may be useful when diseases exhibit similar color and texture patterns but differ in the spatial organization or structural characteristics of affected areas.

Persistent Homology (PH) is a technique of topological data analysis (TDA) that can represent features (such as loops, connected components) at different scales/thresholds. In the field of plant morphology, its application has shown that topological descriptors are able to supply information complementary to that given by classical shape descriptors [23]. The plant-disease category can also be determined based on the topological characteristics among the image intensities, among the parts of a leaf, or among the segmented disease patterns, respectively, designated by PH. The usefulness of these features will depend on whether they can be represented using the image and whether the features to be extracted are of good quality, so their impact on disease classification will be an empirical test.

Graph Neural Networks (GNNs) are designed to learn representations from graph-structured data by aggregating information from the connected nodes. Graph nodes in plant disease analysis may correspond to image regions or locations in a spatial feature map, and edges stand for spatial relationships. Currently, graph-based learning has been explored for classification of plant disease and nutrient deficiency, which shows the applicability of graph representations over plant health analysis [24]. These representations could also be used to explicitly represent relations between image regions and augment CNN features rather than just using traditional feature-map aggregation.

This study aims to design a complementary platform with the name of PlantTaxa, which integrates ResNet50-based visual feature extraction, PH-based topological representation, and GNN-based spatial relationship learning. The output of each individual representation is fused together into a representation through a feature fusion module, and the fused representation is used to classify the plant disease classes. The platform also features environmental contextualization, in addition to AI-driven guidance on plant care, providing support for more comprehensive agricultural decision-making. The proposed experiments involve the evaluation of the individual and combined effects of the three feature branches, relative to a ResNet50 baseline. The main purpose of this evaluation is to determine whether the hybrid representation is useful for classification tasks in terms of classification accuracy and bearing computational burden and functionality of the practical system design.

Recent plant disease research on graphs also shows that CNN–GNN integration is an active research field [25]. Therefore, the novelty of PlantTaxa is not just given by the presence of a GNN, but rather by a combination of the topological features, graph construction, fusion strategy, and integrated decision support functionality.

The key contributions of this study are summarized as follows:

1 **Integrated AI-driven plant health platform:** PlantTaxa offers a single integrated, AI-powered plant health platform, including plant species identification and disease detection with deep learning, climate-adapted plant-care recommendations, an AI-powered chatbot, and a community forum. The platform will combine these capabilities into one platform to deliver easy-to-access plant-health information and context-aware agricultural decision support.

2 **Hybrid visual–topological–graph representation:** A hybrid framework of visual, topological, and graph representations using ResNet50-based visual features, persistent homology-based topological descriptors, and graph neural network-based structural representation for plant-health recognition in 38 categories.

3 **Comparative ablation and system-level evaluation**: This study has four model configurations: the ResNet50 alone, the ResNet50 with PH, the ResNet50 with GNN, and the complete ResNet50–PH–GNN framework. This comparison investigates the contribution of the topological and graph-based components to the classification performance individually and together. Also, major modules of the integrated PlantTaxa platform are tested using functional testing. The basic code is available on https://github.com/usama3051/PlantTaxa, and the complete working APP is available on https://Planttaxa-fyp.vercel.app.

There is still room for investigation regarding how to leverage visual, topological, and graph-based representations in a complementary way to improve plant disease recognition, which has strong potential in deep learning. This research direction is tackled by PlantTaxa, which extracts ResNet50 features and then implements PH and GNN learning prior to disease classification using feature-level fusion. The proposed design explicitly embeds topological descriptors and graph-based relationships into the classification system, unlike a conventional CNN-only system. It is measured methodologically by conducting component-wise ablation experiments, with the overall platform adding disease identification with environmental contextualization and AI-based agricultural guidance. The hybrid architecture should be tested by experiments that can be reproduced, not just taken for granted by adding more and more components.

# 2 Comprehensive Literature Review

Early systems were pipelined systems comprising image acquisition, pre-processing, leaf segmentation, handcrafted feature extraction (color, texture, and shape descriptors of the lesion regions), and classification using shallow learners like support vector machines (SVM), k-nearest neighbors (k-NN), and decision trees [26]. These approaches were interpretable and computationally inexpensive, but their performance depended heavily on manually designed features, which had to be re-engineered for each crop–disease pair and degraded under variable illumination, cluttered backgrounds, and occlusion [26]. Representative studies reported modest accuracies; for example, a random-forest classifier applied to papaya leaf features achieved 70.14% accuracy, the best among several classical baselines evaluated [27]. The brittleness of handcrafted features motivated the shift toward end-to-end representation learning with deep neural networks [28].

The seminal study of Mohanty, Hughes, and Salathé [29][20] fine-tuned AlexNet and GoogLeNet, pre-trained on ImageNet, on 54,306 images of healthy and diseased leaves spanning 14 crop species and 38 crop–disease classes from the PlantVillage dataset [30]. Across 60 experimental configurations, a transfer-trained GoogLeNet achieved 99.35% classification accuracy. Ferentinos [31] extended the evaluation to five CNN architectures on an expanded corpus of 87,848 images covering 25 plant species and 58 classes, with the Visual Geometry Group (VGG) variant attaining the best result of 99.53%. Too et al. [32] compared fine-tuned VGG-16, Inception-v4, ResNet variants, and DenseNet-121, reporting a best accuracy of 99.75% with DenseNet-121, which also offered superior parameter efficiency. Later research using the EfficientNet family continued to validate the result of saturation in the classification accuracy on controlled leaf-image datasets with the reported accuracy of 99.91%–99.95% [24]. One common conclusion in the above studies is that using transfer learning from large natural-image corpora is far superior to training from scratch, especially if there is not a lot of data per class [32][33][34].

The widely used PlantVillage dataset [30] continues to be the standard evaluation standard because the leaves were detached from plants, still life images were taken, and the background was plain. Its imaging conditions, however, are very different from field imaging, which has complex backgrounds, variable illumination, shadows, occlusion, and multiple co-occurring stresses. This mismatch results in high test-time distribution shift. Mohanty et al. [33] found that their model, which had a 99.35% accuracy rate on PlantVillage, failed to reach an accuracy rate of 31% on images taken from uncontrolled sources. Likewise, the accuracy of a lab-trained model in [32] was limited to 33.27% on images in the field, and an accuracy of 65.6% was obtained on the same data set for a field-trained model in [34]. Singh et al. [35] began to tackle field data deficiency by introducing a dataset of 2,598 manually annotated field images from 13 plant species and up to 17 disease classes, collected from the web. Recent field evaluations on images are even worse than lab evaluations, with a vision-transformer-based model achieving 99.96% on PlantVillage but 74% on PlantDoc, and 68% in cross-domain evaluation (trained on PlantVillage and tested on PlantDoc) [36]. All of these results suggest that generalizing from the lab to the field, and not model architecture, is the limiting factor for real-world deployment.

Whereas classification assigns a single label to a leaf image, practical disease management additionally requires localizing and quantifying lesions. Fuentes et al. [37] proposed a method of using detector-based plant disease recognition, training the Faster R-CNN, SSD, and R-FCN architectures with field images of nine tomato diseases and pests in complex backgrounds. The YOLO family of one-stage detectors later took over for real-time applications: Liu, Wang [38] optimized YOLOv3 by adding multi-scale feature detection via image pyramids and anchor clustering by K-means to detect tomato disease images captured in natural environments, achieving a 3.3% mAP@0.5 improvement over the YOLOv8 base model; recent updates, including SerpensGate-YOLOv8 [39] which added dynamic snake convolutions to capture irregular shapes of lesions, achieved a 3.3% mAP@0.5 improvement over the YOLOv8 baseline. Meanwhile, there is a significant research direction that focuses on deployment on resource-constrained devices because large CNNs are not suitable for real-time and low-power applications [40][41]. Lightweight architectures (MobileNet and EfficientNet-B0/B1) attained comparable accuracy (within a few points of the heavyweight models) with a fraction of the number of parameters (and computation) – for example, EfficientNet-B1 achieved 94.7% accuracy in a 101-class benchmark that encompassed laboratory and field imagery and remained suitable for execution on-device [41][42]. Table1 presents a comparison of representative studies according to methodology, dataset, imaging conditions, and reported results.

Table 1: Comparison of the selected studies in the literature

| Study (Year) | Method / Architecture | Dataset (Size, Classes) | Conditions | Reported Performance | Key Notes |
| --- | --- | --- | --- | --- | --- |
| Mohanty et al. (2016) [29 | AlexNet, GoogLeNet; ImageNet transfer learning | PlantVillage (54,306 images; 38 classes) | Lab | **99.35%** (Mohanty et al., 2016 full text) | First landmark CNN study; ~31% on images from other sources |
| Fuentes et al. (2017)[43] | Faster R-CNN, SSD, R-FCN (VGG-16/ResNet backbones) | Tomato field dataset (9 disease/pest classes, complex background) | Field | 59% for one ResNet-101 configuration, per a later review (Frontiers in Plant Science review, 2019) | Introduced detection/localization paradigm; real-time focus |
| Ferentinos (2018) [31] | 5 CNNs: AlexNet, AlexNetOWTBn, GoogLeNet, Overfeat, VGG | PlantVillage expanded (87,848 images; 25 species, 58 classes) | Lab | **99.53% (VGG)**, per secondary summaries (per-model accuracies) | Lab-trained model fell to 33.27% on field images (lab-vs-field analysis, 2019) |
| Too et al. (2019) [32] | Fine-tuned VGG-16, Inception-v4, ResNet-50/101/152, DenseNet-121 | PlantVillage | Lab | **99.75% (DenseNet-121)** | Efficient training (~3 h vs ~12 h for VGG-16) via dense feature reuse |
| Singh et al. (2019) [35] | Dataset paper + 3 baseline models | PlantDoc (2,598 images; 13 species, 17 classes) | Field | +31% accuracy vs prior field baselines | First major field-condition dataset; 300 hours of annotation |
| Liu & Wang (2020) [38] | Improved YOLOv3 (image pyramid, K-means anchors) | Self-built tomato disease/pest set (Shandong, China) | Field | Improved mAP over baseline YOLOv3 (qualitative) | Real natural environments; multi-scale detection |
| Atila et al. (2021) [44] | EfficientNet (transfer learning) | PlantVillage, original + augmented | Lab | **99.91%** / **99.97%** (augmented) | Controlled-data accuracy saturated |
| Chowdhury et al. (2021) | EfficientNet-B7 | Tomato leaf images | Lab | **99.95%** (binary); **99.12%** (6-class) | Fine-grained multi-class tomato benchmark |
| Improved MobileNetV2 study (2023) [45 | Improved lightweight MobileNetV2 | Crop disease images | Lab/mixed | Accuracy comparable to large models at a fraction of parameters | Designed for mobile/edge computing |
| Miao et al. (2025) [46] | SerpensGate-YOLOv8 (DySnakeConv, SPPELAN, Super Token Attention) | Plant disease detection benchmark | Mixed | Precision 0.719; **+3.3% mAP@0.5** vs YOLOv8 | Architecture innovations for irregular lesion shapes |
| Kumar et al. (2025) [47] | MobileNetV2/V3, EfficientNet-B0/B1 | PlantVillage + PlantDoc + PlantWild (101 classes, 33 crops) | Mixed | **94.7% (EfficientNet-B1)** | Mobile-friendly; lab + field data combined |
| Salman et al. (2025) [36] | ViT + Mixture of Experts | PlantVillage (38 classes); PlantDoc (field) | Lab + field | **99.96% (PlantVillage)**; **74% (PlantDoc)**; **68%** cross-domain (vs 48% baseline ViT) | Quantifies domain gap; MoE improves transferability by 20 points |
| Roumeliotis et al. (2025) [48] | GPT-4o (multimodal LLM), zero/few-shot + fine-tuning | PlantVillage apple and corn subsets | Lab | **98.12%** (fine-tuned GPT-4o, apple) vs 96.88% (ResNet-50) | Foundation-model era begins; zero-shot notably weaker |

Three recent trends are evident in the literature. Modern transformer architectures are emerging and have shown benefits in transferability across domains on field data [15], and are being widely used, often in hybrid CNN–transformer models. Second, researchers have examined multimodal large language models for disease diagnosis: They fine-tuned GPT-4o and got it to be 98.12% accurate in the classification of apple leaves, which is higher than ResNet-50's 96.88% accuracy at the same task. But the results of zero-shot performance were still significantly limited [21]. Third, sensing of things out of sight (hyperspectral imaging, which measures hundreds of narrow spectral bands) allows disease detection prior to visual symptoms, but this has been limited by cost, calibration, and spectral variability [22].

PH is a technique from the field of topological data analysis that describes the structure of the data by observing structures like connected components and loops at various filtration levels. PH is also used in plant-image analysis to quantify the leaf shape and morphological variation, and it has been suggested to provide information about the leaf that may not be captured by traditional geometric descriptors [49]. However, morphological analysis is not equivalent to disease classification; the usefulness of PH for identifying plant diseases depends on how image representations are constructed and whether the extracted topological features capture disease-relevant patterns. Unlike GNNs, which process neighborhood-based features and learn the relationships among connected nodes, traditional CNNs achieve this by processing each pixel or feature vector independently. In contrast, graph neural networks (GNNs) process features of neighboring nodes to learn relationships between connected nodes so that structured spatial information can be represented beyond the processing of individual pixels or feature vectors [50]. A graph may be built around regions of space or feature-map locations for plant-image classification, enabling the model to acquire knowledge about the relationships between local visual features.

Recent work has also explored combining convolutional neural networks (CNNs) with graph convolutional networks for plant disease and nutrient-deficiency classification. For instance, [51] introduced PND-Net, a network combining the CNN-based visual representation with graph convolution for plant-health classification. The CNN–GNN integration has already been explored in the field of agriculture, so there is no need to introduce it as a new development in this paper. The scientific motivation for combining ResNet50, PH, and a GNN in PlantTaxa is to bring complementary visual, topological, and relational representations together in a single framework for plant identification, disease recognition, and context-specific agricultural decision support. The efficacy of this combination needs to be tested by controlled ablation experiments, where ResNet50 is tested alone, ResNet50 combined with PH, ResNet50 combined with a GNN, and the full model is tested, using the same data split and testing procedure.

Although there have been recent developments, there are a few limitations in plant leaf disease detection. The reported accuracies in excess of 99% are mostly obtained on small controlled laboratory datasets, while the accuracy can drop by 25–65 percentage points in field conditions [12][15]. The lack of large, well-annotated field datasets and the lack of cross-domain evaluation protocols further limit the evaluation of model generalizability [52][2]. To address these challenges, PlantTaxa targets five key gaps in existing solutions: (1) Integration: combining plant identification, disease detection, climate-adaptive care recommendations, an LLM-powered chatbot, and a community forum within a unified platform; (2) Accessibility: providing a publicly accessible, user-authenticated web application rather than a research-only prototype; (3) Local Context: prioritizing South Asian crops and agricultural conditions; (4) Human–AI Collaboration: integrating AI-generated advice with community knowledge and user interaction; and (5) Climate Integration: incorporating real-time weather information into climate-aware plant care and disease management recommendations. Collectively, these features aim to improve the accessibility, practical utility, and contextual relevance of plant health support in real-world agricultural environments.

# 3 Material and Methodology

PlantTaxa is an integrated plant-health platform that combines image-based classification with contextual agricultural advisory functions. The proposed hybrid classification framework integrates three complementary feature representations: deep visual features extracted by ResNet50, topological descriptors derived through PH, and graph-based structural features learned by a GNN. The resulting representations are combined through feature-level fusion and used to classify an input image into one of 38 plant-health categories. Fig. 2 shows the overall PlantTaxa workflow.

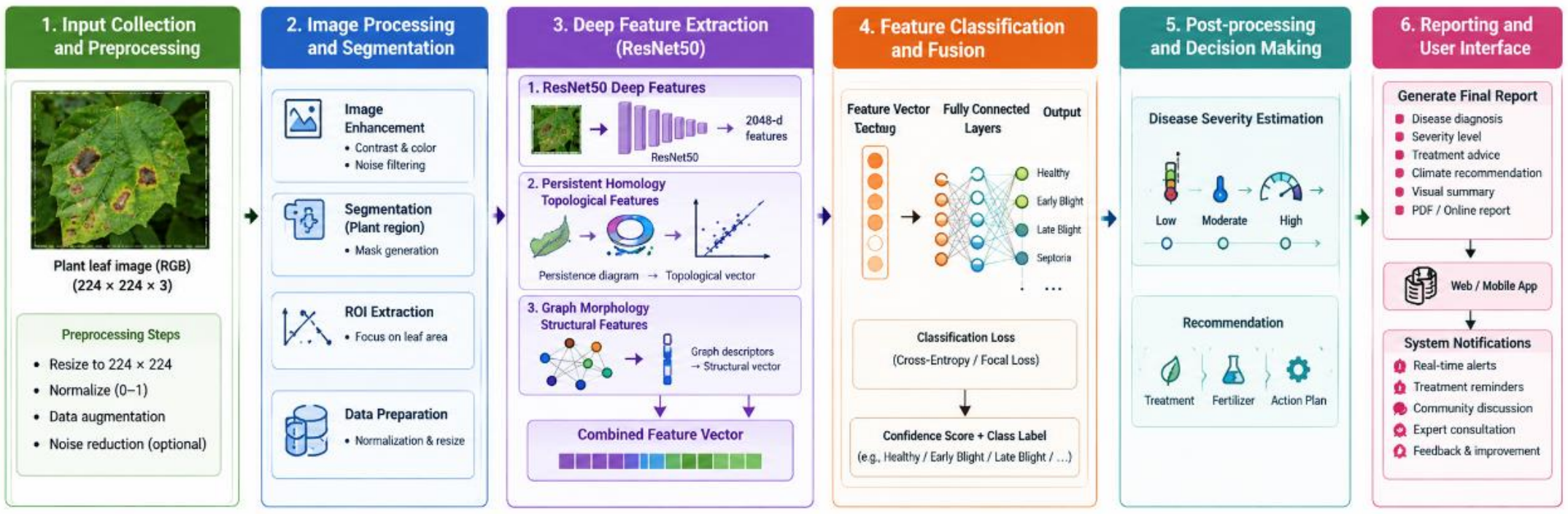

Fig. 1: The workflow of PlantTaxa

The architecture comprises six principal processing stages: image preprocessing, visual feature extraction, topological feature extraction, graph construction and representation learning, feature fusion, and classification. The visual, PH, and GNN branches process the same input image or corresponding representations derived from that image. Their outputs are combined only after each branch has generated its respective feature vector.

## 3.1 Dataset

The proposed PlantTaxa system was trained and evaluated using the publicly available **PlantVillage dataset**, a widely adopted benchmark in plant disease identification and agricultural computer vision research. The dataset comprises high-quality RGB images of plant leaves taken under controlled environmental circumstances, making it ideal for computer vision learning applications. The description of the dataset utilized in this study is presented in Fig. 2. Mathematically, the dataset is defined as a labeled image set.

$$D = \left\{ \left( x_i, y_i \right) \right\}_{i=1}^{N}, \tag{1}$$

where, $x_i \in \mathbb{R}^{H \times W \times 3}$ denotes the RGB image, and $y_i \in \{1, 2, 3......C\}$ represent the disease class label. In this study, the dataset includes $N = 57,106$ image count and $C = 38$ represents the overall classifications encompassing both healthy and diseased situations in several crop species, as shown in Table 2.

The initial step in PlantTaxa is for the user to input the images by the user for testing or validation. Before entering the deep learning pipeline, multiple checks are performed to ensure the input quality of the image, including i) supported image format, ii) RGB channel verification, iii) Minimum resolution verification, and iv) corrupted image detection. The target image formats are included: JPG, JPEG, and PNG. Images with a resolution below 100 × 100 pixels are rejected because insufficient resolution may lead to a negative impact on feature extraction quality.

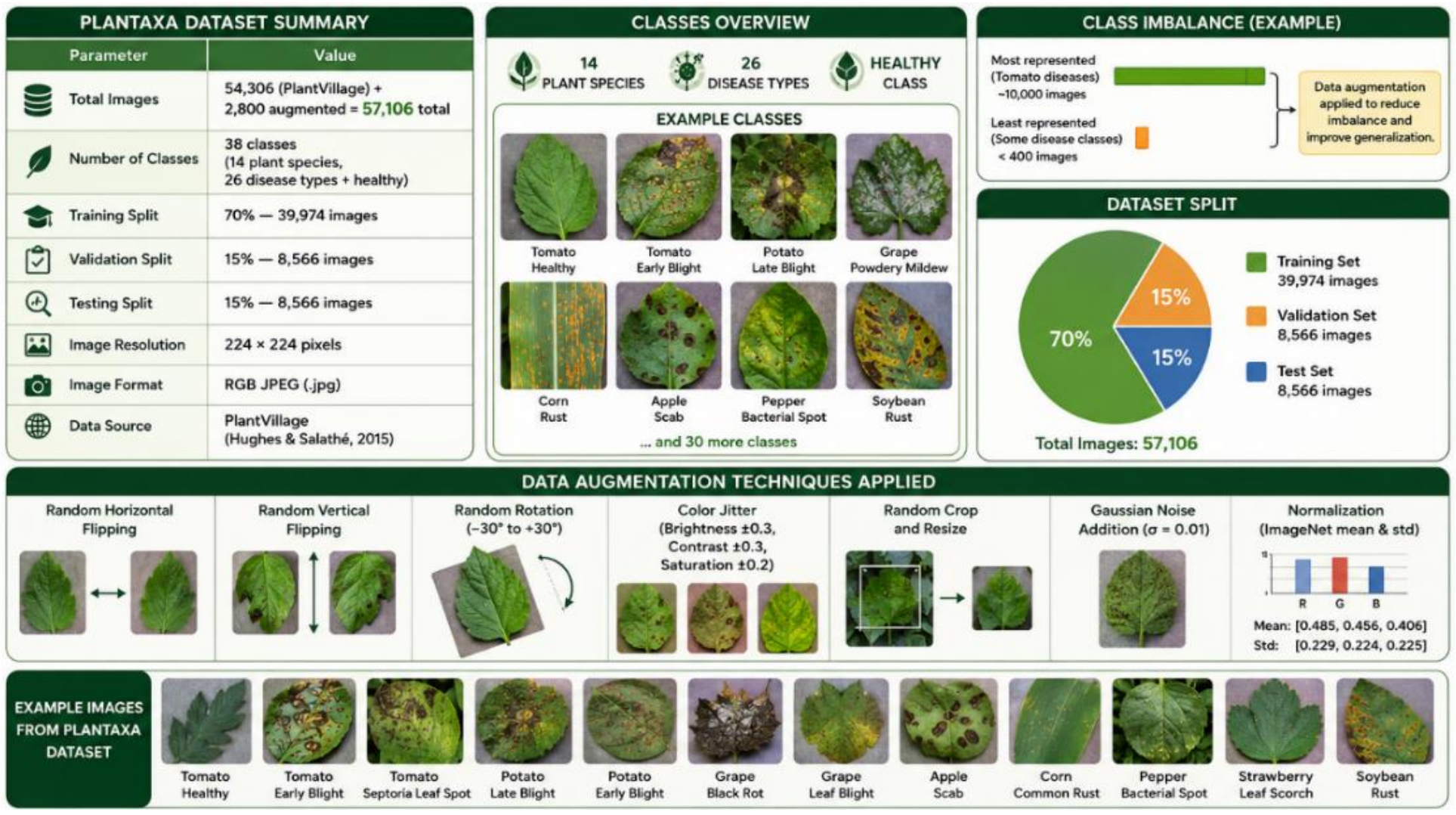

Fig. 2: PlantTaxa dataset complete description

*Dataset composition*: The PlantTaxa dataset was rigorously partitioned into training, validation, and testing subsets to ensure robust learning, prevent overfitting, and enable unbiased performance evaluation of the deep learning model. There are 57,106 RGB images in the final dataset. The entire dataset can be partitioned into non-overlapping subsets for training, validation, and testing:

$$D = D_{train} \cup D_{val} \cup D_{test}, \tag{2}$$

To maintain a balance between learning capacity and assessment reliability, the dataset is split using a standard deep learning ratio of 70:15:15.

$$\left|D_{train}\right| = 0.70N = 39,974, \left|D_{val}\right| = 0.15N = 8566, \left|D_{test}\right| = 0.15N = 8566$$

The training subset is used to adjust the parameters of the deep learning model. This enables the network to learn hierarchical feature representations of plant disease and healthy plant leaf patterns. The validation subset helps track model convergence, optimize hyperparameters, and avoid overfitting by assessing how the model performs on the validation data. The test subset was completely withheld from training and validation. It was only used for final performance evaluation and provided an unbiased assessment of the model's generalization capability on data not used during its development.

Table 2: Complete 38 Categories — Detailed Breakdown

| # | Plant | Disease / Class | Images | Type | Segment Method |
|---|---|---|---|---|---|
| 1 | Apple | Apple Scab | 2,016 | Diseased | Color Segmentation |
| 2 | Apple | Black Rot | 1,987 | Diseased | Edge Detection |
| 3 | Apple | Cedar Apple Rust | 1,760 | Diseased | Color Segmentation |
| 4 | Apple | Healthy | 1,645 | Healthy | Minimal Segmentation |
| 5 | Blueberry | Healthy | 1,502 | Healthy | Minimal Segmentation |
| 6 | Cherry | Powdery Mildew | 1,052 | Diseased | Texture Analysis |
| 7 | Cherry | Healthy | 854 | Healthy | Minimal Segmentation |
| 8 | Corn (Maize) | Cercospora Leaf Spot | 1,642 | Diseased | Color Segmentation |
| 9 | Corn (Maize) | Common Rust | 1,907 | Diseased | Color + Edge |
| 10 | Corn (Maize) | Northern Leaf Blight | 1,908 | Diseased | Edge Detection |
| 11 | Corn (Maize) | Healthy | 1,162 | Healthy | Minimal Segmentation |
| 12 | Grape | Black Rot | 1,180 | Diseased | Color Segmentation |
| 13 | Grape | Esca (Black Measles) | 1,383 | Diseased | Color + Texture |
| 14 | Grape | Leaf Blight | 1,076 | Diseased | Edge Detection |
| 15 | Grape | Healthy | 423 | Healthy | Minimal Segmentation |
| 16 | Orange | Haunglongbing (Citrus Greening) | 5,507 | Diseased | Color Segmentation |
| 17 | Peach | Bacterial Spot | 2,297 | Diseased | Color + Edge |
| 18 | Peach | Healthy | 360 | Healthy | Minimal Segmentation |
| 19 | Pepper (Bell) | Bacterial Spot | 997 | Diseased | Color Segmentation |
| 20 | Pepper (Bell) | Healthy | 1,478 | Healthy | Minimal Segmentation |
| 21 | Potato | Early Blight | 1,000 | Diseased | Color + Edge |
| 22 | Potato | Late Blight | 1,000 | Diseased | Color Segmentation |
| 23 | Potato | Healthy | 152 | Healthy | Minimal Segmentation |
| 24 | Raspberry | Healthy | 371 | Healthy | Minimal Segmentation |
| 25 | Soybean | Healthy | 5,090 | Healthy | Minimal Segmentation |
| 26 | Squash | Powdery Mildew | 1,835 | Diseased | Texture Analysis |
| 27 | Strawberry | Leaf Scorch | 1,109 | Diseased | Color Segmentation |
| 28 | Strawberry | Healthy | 456 | Healthy | Minimal Segmentation |
| 29 | Tomato | Bacterial Spot | 2,127 | Diseased | Color + Edge |
| 30 | Tomato | Early Blight | 1,000 | Diseased | Color Segmentation |
| 31 | Tomato | Late Blight | 1,909 | Diseased | Edge Detection |
| 32 | Tomato | Leaf Mold | 952 | Diseased | Texture Analysis |
| 33 | Tomato | Septoria Leaf Spot | 1,771 | Diseased | Color + Edge |
| 34 | Tomato | Spider Mites | 1,676 | Diseased | Color Segmentation |
| 35 | Tomato | Target Spot | 1,404 | Diseased | Color + Texture |
| 36 | Tomato | Yellow Leaf Curl Virus | 5,357 | Diseased | Color Segmentation |
| 37 | Tomato | Mosaic Virus | 373 | Diseased | Color + Texture |
| 38 | Tomato | Healthy | 1,591 | Healthy | Minimal Segmentation |

All images are resized to a common spatial resolution of 224 × 224 pixels to ensure that the input dimensions are the same throughout the collection. This standardization is essential for model learning and processing as it allows feature extraction to be the same across all samples without having to match the features in space.

**Class Imbalance Problem:** The existence of a notable class imbalance among disease categories is one of the main issues with the PlantVillage dataset. Several minority disease groups have fewer than 400 images in the data set, while certain diseases, notably tomato diseases, constitute the bulk, with almost 10,000 images. This class imbalance may lead to the bias of the training of the deep learning network and may cause the network to learn better from majority classes than from the minority classes, which is uncommon disease categories.

The imbalance ratio (IR) can be used to assess the severity of class imbalance.

$$IR = \frac{N_{\max}\,(number\ of\ samples\ in\ the\ majority\ class)}{N_{\min}\,(number\ of\ samples\ in\ the\ minority\ class)} \tag{3}$$

High imbalance ratio means that there is a significant difference between the numbers of pupils in each class. This imbalance in agricultural disease classification may lead to numerous learning issues, such as: i) bias towards the majority disease groups, ii) lower F1-score and recall for minority classes, iii) reduced sensitivity to uncommon diseases, iv) unstable gradient optimisation during training, and v) decreased capacity for model generalization. To address these constraints, the PlantTaxa framework uses substantial data augmentation techniques to artificially enhance the variety of minority-class samples while retaining disease-specific visual characteristics.

In addition to augmentation, weighted loss optimization allows for class-balanced learning. The weighted cross-entropy loss function is expressed as follows:

$$L_{WCE} = -\frac{1}{N}\sum_{i=1}^{N}\sum_{j=1}^{C} w_j y_{ij} \log(\hat{p}_{ij}), \tag{4}$$

where, $N$ represents the number of training samples in a mini-batch; $C$ denotes the number of disease classes (38 in this study). $w_i$ signifies the class-balancing weight applied based on inverse class frequency, $y_{ij}$ represents the ground truth of the class label, and $\hat{p}_{ij}$ represents the anticipated class probability generated by the network.

## 3.2 Data Augmentation Techniques

During the training phase, numerous data augmentation strategies were employed to increase the proposed PlantTaxa framework's generalization capabilities and resilience. These adjustments simulate real environmental variability, increasing dataset variety while retaining disease-specific properties. Data augmentation artificially increases dataset diversity by generating changed replicas of original leaf photos that maintain disease-related visual characteristics.

The augmentation process can be mathematically represented as:

$$x_i^{aug} = T(x_i), \tag{5}$$

where, $x_i$ shows the original RGB image, and $T(\bullet)$ denotes the augmentation transformation function consisting of multiple stochastic procedures.

*Random Horizontal and Vertical Flipping*: To simulate various leaf orientations during image capture, random horizontal and vertical flipping operations were employed. Plant leaves in real agricultural environments could appear in any direction based on camera position, wind conditions, and natural leaf arrangement. Flipping augmentation allows the model to acquire orientation-invariant disease representations while decreasing sensitivity to spatial alignment. The flipping transformation can be stated as follows:

$$FT(X,Y) = I(W-X,Y) \quad \text{or} \quad FT(X,Y) = I(X,H-Y), \tag{6}$$

where, $I(X,Y)$ denotes the original image coordinates, W and H denote image width and height, respectively, and $FT(X,Y)$ defines the flipped image.

*Random Rotation (−30° to +30°):* To approximate natural fluctuations in camera angle and leaf location, rotational augmentation was conducted between -30 and +30 degrees. This procedure stops the network from learning fixed spatial patterns while improving rotational invariance for disease detection. The rotational transformation matrix is defined as follows:

$$RT(\theta) = \begin{bmatrix} \cos(\theta) & -\sin(\theta) \\ \sin(\theta) & \cos(\theta) \end{bmatrix} \tag{7}$$

The transformed coordinates are computed as:

$$\begin{bmatrix} X' \\ Y \end{bmatrix} = RT(\theta) \begin{bmatrix} x \\ y \end{bmatrix} \tag{8}$$

Color Jittering: Color jitter was added to make it more tolerant of illumination changes due to light intensity from the sun, greenhouse lighting conditions, shadows, overcast weather, and different exposure variations of smartphone cameras. The brightness, contrast and saturation were randomly perturbed over pre-determined ranges: i) brightness: $\pm 0.3$, ii) contrast: $\pm 0.3$, and iii) saturation: $\pm 0.2$.

*Random Crop and Resize:* This was done to help the network learn to look at local symptoms of disease (e.g. lesions, patches of discoloration, fungal spots etc.) as well as looking at the overall shape of the leaf. This method enhances geographic generalization and the disease-specific local patterns detected by the model.

*Gaussian Noise Addition:* In order to replicate sensor flaws and noisy image capture circumstances commonly found in actual agricultural monitoring systems, Gaussian noise augmentation was implemented. This method will make a plant more resistant to environmental disruptions and to sub-quality field photographs. The Gaussian noise model is depicted as:

$$x_i^{noise} = x_i + Gn(0, \sigma^2) \tag{9}$$

ImageNet Normalization: After augmentation, all images were normalized using the default statistical parameters of ImageNet to ensure consistent gradient propagation and to be compatible with the pretrained networks in transfer learning.

Mathematically the normalization process is:

$$\Gamma_{norm} = \frac{\Gamma - \mu}{\sigma} \tag{10}$$

where $\Gamma$ represents the input pixel intensity, $\mu$ shows the channel-wise mean, and $\sigma$ is the standard deviation.

The normalization parameters applied in this study were:

- Mean: [0.485, 0.456, 0.406]
- Standard deviation: [0.229,0.224,0.225]

To enable efficient computation, the batch dimension is added: $T_b \in \mathbb{R}^{1 \times 3 \times 244 \times 244}$.

## 3.3 Feature Extraction:

Fig. 3 illustrates the general design of the proposed framework for feature extraction. To achieve reliable plant disease detection, the proposed technique combines deep convolutional features, topological traits, and graph-based structure representations. Unlike traditional CNN-based approaches, which depend only on visual appearance aspects, the proposed framework incorporates additional feature learning processes to gather disease-related data from diverse viewpoints. The complete framework consists of seven major stages: i) input leaf image acquisition, ii) image preprocessing, iii) ResNet50-based deep feature extraction, iv) Persistent Homology-based topological feature extraction (PH), v) Graph Neural Network-based structural feature extraction (GNN), vi) multi-domain feature fusion, and vii) disease classification.

The proposed PlantTaxa classification framework integrates three complementary representations: visual feature extraction using ResNet50, topological descriptors derived through PH and spatial structure features learned using GNN. These representations are connected through feature-level fusion and passed to a fully connected classification head to predict the plant species classes.

*ResNet50-based deep feature extraction:* Feature extraction is the crucial part of classifying the image and detecting the disease. In the literature, various architectures of the feature extraction model are proposed, including AlexNet [29], VG GNet [30], and GoogleNet [31]. These models have a bottleneck in training speed due to large computational complexity. To address the complexity of the computation, ResNet50 comes intResNet50 is adopted to extract visual features. ResNet50 is an abbreviation of the residual network, a deep convolutional Neural Network (CNN) architecture proposed in 2015. It has 50 layers built using bottleneck residual blocks and is widely used due to its ability to train very deep networks without suffering from the vanishing gradient problem. ResNet50 was chosen for PlantTaxa due to its proven performance on image classification tasks and its ability to overcome the vanishing gradient problem through skip connections.

Given the proposed input Image (I), the ResNet50 backbone extracts a special feature map. Global average pooling (GAP) converts this feature map into a fixed-length visual descriptor.

$$F_{CNN} = \text{ResNet50}(I) \tag{11}$$

*Residual Learning and Bottleneck Block:* The architecture is built around residual (shortcut) connections defined by the following equation:

$$H(x) = F(x, W_i) + x \tag{12}$$

Where $H(x)$ is the desired underlying mapping, $F(x, W_i)$ is the residual mapping learned by the stacked layers, and $x$ is the identity shortcut connection. This allows gradients to flow directly through the shortcut path during backpropagation, preventing gradient vanishing.

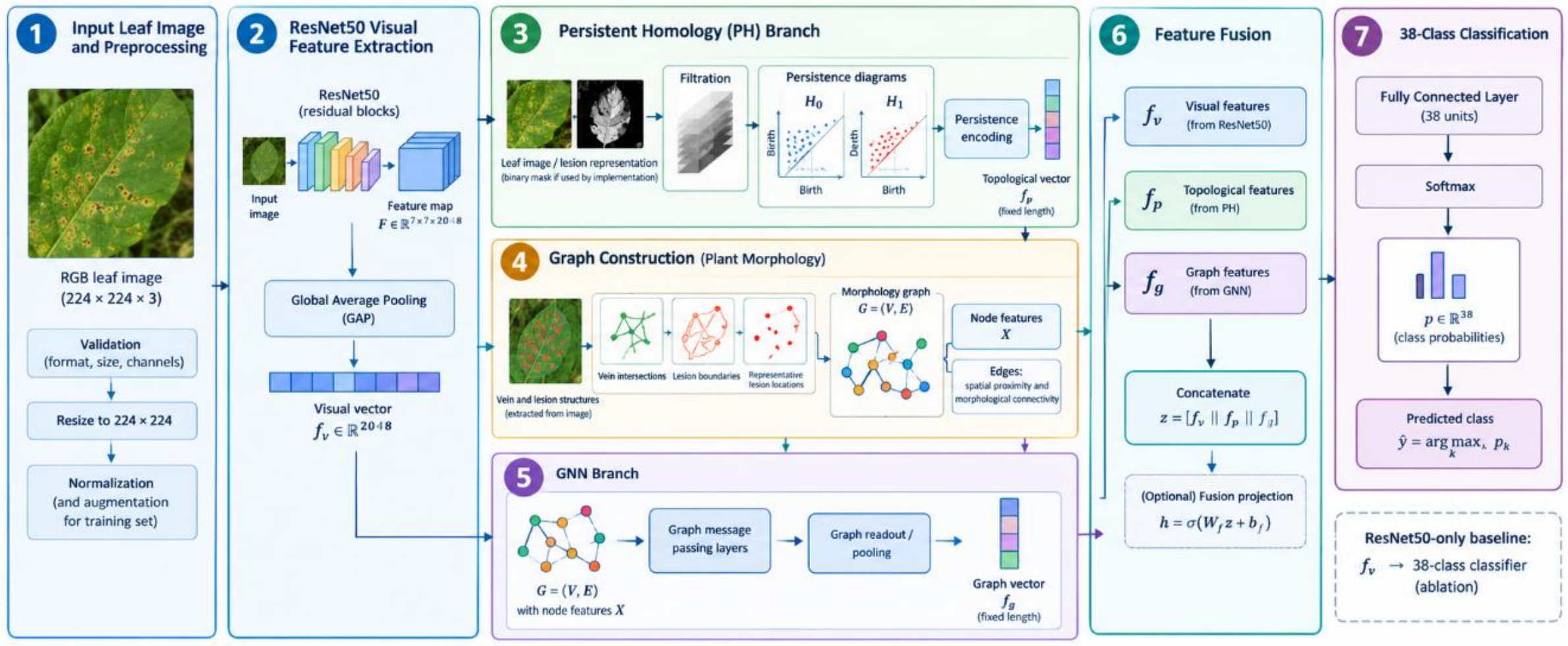

**Fig. 3: Proposed Architecture for feature extraction**

Each bottleneck block in ResNet50 consists of three convolutional layers with Batch Normalization and ReLU activation:

- 1×1 Conv (dimension reduction): reduces channels, e.g., 256 → 64
- 3×3 Conv (main computation): applies spatial convolution
- 1×1 Conv (dimension expansion): expands channels back, e.g., 64 → 256

Batch Normalization and ReLU activation follow each convolution operation. The bottleneck block can be formulated as:

$$y = \mathrm{Re}LU(BN(W_3 \times \mathrm{Re}LU(W_2 \times \mathrm{Re}LU(W_1 \times x)))) + W_s \times x \tag{13}$$

Where $W_1$, $W_2$, $W_3$ are the convolutional weight matrices, BN denotes Batch Normalization, and $W_s$ is the shortcut projection matrix (used only when channel dimensions change).

***Global Average Pooling (GAP) and Feature Vector Generation:*** After going through the last residual step, ResNet50 produces a feature map of size:

$$7 \times 7 \times 2048$$

GAP is applied to convert the spatial feature maps into a compact feature vector. The GAP operation is defined as:

$$z_k = \frac{1}{H \times W} \sum_{i=1}^{H} \sum_{j=1}^{W} x_{ijk} \tag{14}$$

Where $x_{ijk}$ represents the activation value, and H /W are spatial dimensions. Following GAP, the output becomes:

$$2048 - dimensional\ feature\ vector$$

represented as:

$$z_{CNN} = GAP(F_{CNN}) \tag{15}$$

This vector depicts the semantic appearance aspects of plant diseases.

***Persistent Homology-Based Topological Feature Extraction:*** CNNs generate strong semantic representations; however, they mostly capture appearance information and have the potential to miss complex geometric features of lesions. Hence, it is suggested that Persistent Homology can be used to elucidate Topological Properties.

The first transformation is to a binary mask for the lesion region. A filtering process is performed with a gradual variation of the intensity thresholds in order to analyze the evolution of the topological structures. Persistent Homology extracts important topological properties, including Connected components, holes, and cavities. These features are shown using persistence diagrams, with each point representing the birth and death of a topological feature. The persistence diagram is converted into a numerical vector:

$$F_{Topo} = \phi(D) \tag{16}$$

where $\phi(\bullet)$ denotes the persistence encoding function, $D$ represents the persistence diagram, $D = \{b_i, d_i\}_{i=1}^{N}$, $b_i$ represents the birth and $d_i$ denotes the death of $i^{th}$.

The RGB image is converted into a normalized grayscale image G. A sublevel-set filtration is defined as:

$$X_{\tau} = \{(u,v) \mid G(u,v) \leq \tau\} \tag{16-b}$$

where $\tau$ is the intensity threshold and $(u,v)$ denotes the pixel location.

Persistent homology computes the persistence diagrams for connected components and loops

$$D_k = \mathrm{PH}_k\{(X_{\tau})_{\tau}\}, \qquad k \in \{0,1\} \tag{16-c}$$

The diagrams are converted into a fixed-length feature vector

$$z_{PH} = Encode(D_0, D_1) \tag{16-d}$$

Here $D_0$ denotes the connected components and $D_1$ represents the loops and holes. The persistence diagrams are transformed into a fixed-dimensional numerical representation to enable integration with the deep feature extraction branch. This transformation encodes the birth and death information of the detected topological features into a numerical feature vector, denoted by $f_{PH} \in \mathbb{R}^{d_{PH}}$, where $d_{PH}$ represents the dimensionality of the resulting topological feature vector. The extracted representation is subsequently integrated with the ResNet50 and graph-based feature representations during the feature fusion stage.

***Graph Morphology-Based Structural Feature Extraction:*** The distribution of lesions and the structural arrangement of leaf veins are usually impacted by plant diseases. A graph-based representation is created to capture these connections. The extracted vein and lesion structures are presented as a graph.

$$G = (V, E) \tag{17}$$

where $V$ represents the nodes corresponding to special locations in the ResNet50 feature Map, and $E$ denotes the connections between nodes.

***Graph Construction*:** The graph is created employing the preprocessed leaf representation. Graph nodes are structural areas that include vein intersections, lesion borders, and representative lesion locations. Edges are formed between nodes based on spatial proximity and morphological connectedness. The leaf image in this transformation is converted from a normal grid of pixels into a structured relational representation that can be used to evaluate changes in the topology and organization due to disease. For each constructed graph, several graph morphological descriptors are extracted, as illustrated in Table 3.

The graph nodes are identified from the structural locations extracted from the preprocessed leaf representation. These locations include vein intersections, lesion boundary points, and representative locations within lesion regions. Each identified location is represented as a node in the graph. Thus, the graph represents the spatial distribution and structural relationships of the extracted leaf regions. The number of nodes may vary between input images depending on the number of structural locations identified during graph construction.

Edges are established by evaluating the spatial proximity and morphological connectedness between the identified nodes. Two nodes are connected when they satisfy the neighborhood relationship defined during graph construction. The resulting edge set represents the spatial relationships among the extracted structural locations.

Table 3: Graph construction protocols

| Graph feature | Formula | Description | Role in Plant Disease Structural Analysis |
| --- | --- | --- | --- |
| Node degree | $D(v) = \left\lvert \left\{ u : (v,u) \in E \right\} \right\rvert$ | Node degree describes the number of connections associated with a node | It measures local structural connectivity in areas where disease-induced lesion enlargement or venous deterioration changes node connection patterns and degree distributions. |
| Clustering Coefficient | $CC(v) = \frac{2T(v)}{k(v)(k(v)-1)}$ | where $T(v)$ represents the number of connections among neighboring nodes and $k(v)$ is the degree of node v. | It evaluates whether structural areas are organized in a structured way. Disease infection can cause abnormal patterns of veins, usually as a result of aggregation of lesions or fragmentation of the veins. |
| Betweenness Centrality | $BC(v) = \sum_{s \neq v \neq t} \frac{\sigma_{st}(v)}{\sigma_{st}}$ | where $\sigma_{st}$ represents the number of shortest paths between nodes s and t, and $\sigma_{st}(v)$ denotes paths passing through node v. | Nodes with high centrality are typically associated with crucial structural sites, such as major vein intersections. Disease progression may harm these areas, resulting in alterations in centrality distribution. |
| Edge Density | $\rho = \frac{2\lvert E \rvert}{\lvert V \rvert \left( \lvert V \rvert - 1 \right)}$ | Edge density measures the overall connectivity level of the graph | Dense and well-linked graphs often reflect maintained leaf structures, whereas disease-related deterioration might result in fragmented or uneven connections. |
| Motif Structures | | Graph motifs represent frequently occurring local subgraph patterns. | Graph motifs structures capture repeated biological organization patterns, such as branching vein structures or irregular lesion clusters. |

***Graph Neural Network-Based Structural Representation Learning:*** Handcrafted graph descriptors give interpretable structural measures, but they may not capture intricate nonlinear connections between graph components. As a result, a GNN is used to automatically train discriminative structure representations from the created graph. The graph convolution operation combines data from surrounding nodes:

$$h_v^{(l+1)} = \sigma\left( W^{(l)} \sum_{u \in N(v)} \frac{h_u^{(l)}}{|N(v)|} \right) \tag{18}$$

where, $h_v^{(l+1)}$ denotes a feature embedded by the nodes $v$ at layer $l$, $N(v)$ represents the neighboring node, $W^{(l)}$ illustrates the learnable parameter, and $\sigma$ is the action function. Through iterative neighborhood aggregation, the GNN learns both:

- global graph organization
- local structural patterns

The GNN processes the constructed graph through successive neighborhood-aggregation operations. At each layer, the representation of a node is updated by combining its own features with information aggregated from its neighboring nodes. The updated node representations are subsequently passed to the next graph-processing layer. This iterative process enables the network to learn local structural relationships and higher-level graph representations from the input graph.

After L graph-convolution layers, the node features are aggregated

$$z_{GNN} = \mathrm{Readout}(\mathrm{H}^{(L)}) \tag{19}$$

The result, $z_{GNN}$ is the graph-level feature vector. The Readout operation aggregates the learned node representations into a single graph-level feature vector. In this study, global mean pooling is applied to combine the node representations by calculating their element-wise average. The resulting graph-level representation provides a fixed-dimensional description of the structural information learned from the input graph and is subsequently used in the feature-fusion stage.

***Feature Fusion:*** The deep semantic characteristics from ResNet50, the topological features from PH, and the structural features from GNN are three complementary feature representations extracted using the proposed framework. A feature fusion approach is employed to integrate these diverse representations into a single feature space since each branch captures unique aspects of plant diseases.

The semantic feature vector extracted by ResNet50, known as $F_{CNN}$, encodes high-level visual information including lesion color, texture, and shape. The PH branch generates a topological feature vector, $z_{PH}$, that describes the connectedness, complexity, and cavity structure of lesion patches. Meanwhile, the GNN branch generates a graph feature vector, abbreviated as $z_{CNN}$, which depicts the structural structure of leaf veins and the spatial distribution of lesions.

These three feature vectors are concatenated along the feature dimension to create a full illness representation:

$$z_{Fusion} = z_{CNN} \| z_{PH} \| z_{GNN} \tag{20}$$

where, $\|$ represents the concatenation operation and $z_{Fusion}$ denotes the fused feature vector.

Unlike individual feature extraction methods, which rely on a single information source, the proposed cross-domain fusion strategy integrates semantic, topological, and structural information into a unified representation. This allows the model to incorporate complementary illness aspects that could not be fully represented by a single feature domain.

Following concatenation, the fused feature vector is transmitted through a fully connected layer to learn the interactions between the heterogeneous characteristics and project them into a more discriminatory latent feature space. A dropout layer is then used to randomly deactivate a portion of neurons during training, minimizing feature co-adaptation and enhancing the model's generalization capacity. The altered feature representation can be stated as follows:

$$F_{Final} = Dropout\left[\mathrm{Re}LU\left(\Gamma F_{Fusion} + bias\right)\right] \tag{21}$$

where, $\Gamma$ represent the trainable weight matrix, $F_{Final}$ is the final fused feature representation utilized for classification.

## 3.4 Disease Classification and Confidence Estimation

After the cross-domain feature fusion module produces the final fused feature representation $F_{Final}$ the feature vector is transmitted to a specialized fully connected (FC) classification layer. The FC layer transfers the fused representation to the disease class space, yielding a collection of class-specific prediction scores (logits). The categorization process is expressed as

$$\mathbb{Z} = W_c F_{Final} + b_c \tag{22}$$

where $F_{Final} \in \mathbb{R}^{2048}$ represents the fused feature vector, $W_c \in \mathbb{R}^{36 \times 2048}$ illustrates the learnable weight matrix, $b_c \in \mathbb{R}^{38}$ is the bias vector, and $\mathbb{Z} \in \mathbb{R}^{38}$ denotes the logits corresponding to the 38 disease categories.

To calculate class probabilities, the logits are normalized with the Softmax activation function:

$$p(y_i) = \frac{\exp(\mathbb{Z}_i)}{\sum_{j=1}^{38} \exp(\mathbb{Z}_i)} \tag{23}$$

where $p(y_i)$ denotes the probability that the input image belongs to the $i^{th}$ disease class.

The final disease label is decided by identifying the class with the greatest probability:

$$\hat{y} = \arg\max_{i} p(y_i) \tag{24}$$

where $\hat{y}$ is the predicted disease category.

In addition to disease prediction, the proposed framework calculates the confidence in each prediction. The confidence score is defined as the highest probability received from the Softmax output.

$$C = \max_{i} P(y_i) \tag{25}$$

where, C is the confidence level of the class prediction. A higher confidence value means that the model is more confident in its prediction; a lower value means more uncertainty over disease categories. To improve diagnostic reliability, a confidence threshold of 0.60 is used. If the confidence score is satisfactory: $C \geq 0.60$. The final classification result is the disease label and its confidence score. Alternatively, when $C < 0.60$, the prediction is considered unclear; the algorithm encourages the user to upload a sharper leaf image for reanalysis. This confidence estimation mechanism aids in the reduction of unreliable predictions caused by low image quality, occlusions, or disease symptoms that appear identical across numerous classes.

## 3.5 Environmental context integration

Plant disease development and successful treatment are greatly influenced by temperature, humidity and precipitation. Therefore, this system incorporates a real-time environmental context integration module, which will include information on the climatic conditions of the area in which the disease is found. This context-specific knowledge enables to identify more relevant and realistic disease management recommendations.

Once the disease classification is done, the system fetches weather data from a weather service API based on the user's geographic location. Environmental characteristics obtained are ambient temperature ($T$), relative humidity ($H$) and rainfall ($R$) that are well known as an important factor in pathogen growth and disease development. The environmental context is represented as:

$$E = \{T, H, R\}$$

To deliver context-aware recommendations, environmental data is combined with disease prediction results to provide a single contextual representation:

$$Contex = \{P, D, S, E\}$$

$P$ is the plant species, $D$ is the projected disease label, $S$ is the classification confidence score, and $E$ is the environmental context gathered from the meteorological service.

The integrated context enables the system to recommend based on what disease is being identified as well as the environmental factors present. Fungal diseases might appear sooner in regions that experience high humidity and a lot of rain, and need to be monitored and treated more often to prevent them. Conversely, irrigation programs and disease control and management practices may be changed during dry weather. The proposed framework integrates environmental data in the decision-making process, resulting in recommendations that are more aligned with the local climate context, thus improving their applicability and seasonal responsiveness.

The created contextual representation is then passed to the AI-based disease recommending module, where it is utilized as additional data to create specific treatments and preventive action proposals.

## 3.6 AI-powered recommendation generation

Once the disease is classified and the disease context is combined with the meteorological data , the proposed framework uses an AI-based module to generate specific disease management recommendations for the user. The classification module classifies the category of the disease by calculating the corresponding confidence score, and the recommendation module translates these classification results from the disease into practical treatment and prevention recommendations through the Large Language Model (LLM).

The environmental context integration module produces the contextual representation *C*R, and then uses it for recommendations. This context information comprises the recognized plant species, likely disease label, level of classification confidence, and relevant environmental circumstances. The framework uses this information to create a structured prompt that provides an overview of the diagnostic result and context in the environment. The prompt formation procedure is explained as follows:

$$prompt = f(CR)$$

where $f(\bullet)$ shows the prompt function that converts the contextual information into a structured natural language query suitable for the language model.

The generated prompt is then forwarded to the OpenAI GPT-based large language model, which assesses the context and offers particular recommendations. The recommendation-generating process is presented as:

$$Recomt = GPT(prompt)$$

The generated answer includes detailed information on disease management, such as the description of the disease, recommended disease management techniques, prevention and control measures, and information on how to take care of plants under the conditions existing in the current environment. As opposed to conventional expert systems that get pre-stored answers from a fixed knowledge base, the proposed module recommends answers that are suited to the current context and consider the disease diagnosis and the environmental information.

The recommendation-generating pipeline consists of the following successive steps:

- The contextual representation CR created in the preceding module is received.
- Contextual information is employed to create structured prompts.
- The prompt is forwarded to OpenAI's GPT-based language model.
- The language model produces specific recommendations, which include:
  - Detailed explanation of the disease
  - Procedure for treatment according to the disease
  - Early prevention strategies
  - Options for chemical or organic control
  - Recommendations for plant care that are specific to the current weather conditions
- The generated recommendations are displayed to the user via the application interface, along with the predicted disease label and confidence score.

## 3.7 Training Strategies

A transfer-learning approach based on an ImageNet-pretrained ResNet50 backbone was used to train the PlantTaxa disease classification model. Categorical cross-entropy loss, Adam optimization, ReduceLROnPlateau, progressive fine-tuning, and validation-based early stopping were all incorporated into the training process. The goal was to modify the pretrained visual representation for the plant disease classification task while keeping the optimization process under control and preventing needless changes to the pretrained parameters during the first training phase.

*Classification Objective and Cross-Entropy Loss:* Multi-class categorization across $CS=38$ disease classes is carried out using PlantTaxa. The training objective was the categorical cross-entropy loss. For a mini-batch containing N samples, the loss is defined as

$$L_{ce} = -(1/N) \times \sum\nolimits_{i} \sum\nolimits_{j} \xi_{ij} \times \log(\hat{\xi}_{ij}), \tag{26}$$

where $\xi_{ij}$ is the one-hot true label (1 if sample i belongs to class j, else 0), and $\hat{\xi}_{ij}$ denotes the predicted probability for class *j*.

The predicted probabilities are mathematically obtained from the classification logits $a_{ij}$ using

$$\xi_{ij} = \frac{\exp(a_{ij})}{\sum_{k=1}^{CS} a_{ik}} \quad . \tag{27}$$

Since only the ground-truth class has $a_{ij}$, the negative logarithm of the probability corresponding to each sample's appropriate disease category simply determines the loss for each sample. As a result, predictions that give a greater probability to the correct class have lower loss values, whereas predictions that assign a low probability to the correct class have a higher penalty.

During model training, the classification layer generates logits, which are fed directly into the cross-entropy loss. As a result, no explicit Softmax operation is applied before the loss computation. During inference, Softmax is applied to the output logits to generate normalized class probabilities, from which the projected disease class and confidence score are calculated.

*Adam Optimization*: The model parameters were adjusted using the Adam optimizer (Adaptive Moment Estimation). Adam keeps track of the first and second moments of the gradients and utilizes them to alter the parameter updates. At iteration *t*, the gradient of the training objective with respect to the trainable parameters $\boldsymbol{\theta}$ is:

$$\mathbf{g}_t = \nabla_{\theta} L_{ce}(\boldsymbol{\theta}_t) \tag{28}$$

Adam keeps an exponential moving average of the first and second moments of the gradients:

$$\mathbf{m}_t = \beta_t \mathbf{m}_{t-1} + (1 - \beta_1)\mathbf{g}_{\mathbf{t}}, \tag{29}$$

$$\mathbf{v}_t = \beta_2 \mathbf{v}_{t-1} + (1 - \beta_2)\mathbf{g}_t^2, \tag{30}$$

where, $\mathbf{m}_t$ and $\mathbf{v}_t$ denote the first- and second-moment estimates, respectively. The square in Eq. (29) is applied element by element. Bias-corrected estimates can be obtained as follows:

$$\mathbf{m}_t = \frac{\mathbf{m}_t}{1 - \beta_1^t}, \tag{31}$$

$$\hat{\mathbf{v}}_t = \frac{\mathbf{v}_t}{1 - \beta_2^t} \tag{32}$$

The parameters are then updated according to

$$\boldsymbol{\theta}_{t+1} = \boldsymbol{\theta}_t - \eta_t \frac{\hat{\mathbf{m}}_t}{\sqrt{\hat{\mathbf{v}}_t} + \varepsilon}, \tag{33}$$

where, $\eta_t$ is the learning rate and $\varepsilon$ is a small constant used for numerical stability. The initial learning rate was set to $\eta = 0.001$ , $\beta_1 = 0.9$ and $\beta_2 = 0.999$.

*Learning-Rate Scheduling:* Transfer learning was used to initialize the ResNet50 feature extractor with ImageNet-pretrained weights. During the first five training epochs, layers 1-4 of the pretrained backbone were frozen, while the task-specific classification components remained trainable. This initial stage allowed the newly inserted classification layers to adjust to the 38-category disease classification task while retaining the pretrained representations.

After the first five epochs, the previously frozen layers were unfrozen, and the model was fine-tuned using a reduced learning rate of $\eta = 0.001$. To enable gradual adaptation to the target plant-disease domain, the lower learning rate was used to fine-tune the pretrained parameters during the fine-tuning process. The trainable parameters were then optimized via the same Adam-based optimization technique.

Inference: When a trained model makes an inference, it produces a vector of class logits, then applies the Softmax function given in Eq. (2) to transform the logits into normalized class probabilities. The predicted disease category is then determined by identifying the class with the highest probability:

$$\hat{c}_i = \underset{j \in \{1,2....CS\}}{\arg\max} \hat{\xi}_{ij} \tag{34}$$

The corresponding probability $\xi_{ij}$ is reported as the model's predicted probability for the selected category.

## 3.8 Validation and Testing Strategy

The dataset was split into training, validation, and independent test subsets using a 70:15:15 ratio. The training subset was only used to optimize the trainable model parameters, while the validation subset was used to monitor model behavior during training and fine-tuning. At the end of each training epoch, validation loss and validation accuracy were calculated for the validation samples. The ReduceLROnPlateau scheduler used the validation loss to decide whether to reduce the learning rate, whereas validation performance was used to monitor convergence and model generalization during model development. It is important to note that the validation samples were not used to compute gradients or update model parameters directly.

After training and fine-tuning, the model was evaluated on the independent test subset. The test set was not used to optimize parameters, adapt learning rates, or make other model development decisions. Thus, the test subset was designated for estimating the trained model's classification performance on previously unseen samples.

Test performance for the 38-class disease classification task was evaluated using overall accuracy, macro-precision, macro-recall, macro-F1, weighted-F1, and a confusion matrix. The accuracy was calculated as:

$$Accuracy = \frac{1}{N_{test}} \sum_{i=1}^{N_{test}} \mathbb{I}(\hat{c}_i = c_i) \tag{35}$$

where $N_{test}$ is the number of test samples, $c_i$ represents the ground-truth class, $\hat{c}_i$ denotes the predicted class (Eq. 31), and $\mathbb{I}(\bullet)$ equal to 1 when the predicted class is correct, and 0 otherwise.

Each disease category precision, recall, and F1-score were calculated using a one-vs-rest formulation. Macro-averaged precision, recall, and F1-score were then calculated by assigning equal importance to each of the ($CS=38$) disease categories. The mathematical representation of all matrices is presented in Table 6.

Table 4: Performance matrix for Disease category *j*.

| Metric | Mathematical Formula | Macro-Average |
| --- | --- | --- |
| Precision | $\text{Precision} = \frac{TP_j}{TP_j + FP_j}$ | $\text{Macro-Precision} = \frac{1}{C}\sum_{j=1}^{C} \text{Precision}_j$ |
| Recall | $\text{Recall} = \frac{TP_j}{TP_j + FN_j}$ | $\text{Macro-Recall} = \frac{1}{C}\sum_{j=1}^{C} \text{Recall}_j$ |
| F1-score | $\text{Recall} = \frac{\text{precision}_j \text{Recall}_j}{\text{precision}_j + \text{Recall}_j}$ | $\text{Macro-F1} = \frac{1}{C}\sum_{j=1}^{C} F1_j$ |
| Weighted-F1 | $\text{Weighted-F1} = \sum_{j=1}^{C} \frac{n_j}{N_{test}} F1_j$ | Weighted average across classes |

Here, $TP_j, FP_j, \text{and } FN_j$ are the true positive, false positive, and false negative counts for disease class *j,* respectively, $n_j$ represents the number of test samples that belong to class *j*. The macro-F1 gives equal importance to all disease categories; weighted-F1 reflects the class distribution in the test set and therefore provides a complementary aggregate measure. Finally, a confusion matrix was generated to examine class-level prediction patterns across the 38 disease categories. It provides a direct representation of correctly and incorrectly classified samples and facilitates identification of disease categories that exhibit relatively frequent confusion with other classes.

## 3.9 OpenAI-Powered Chatbot: Disease Advisory Flow

After the disease is classified, the predicted disease name and confidence score are sent to the OpenAI GPT API to produce a natural language advisory response. The system builds a structured prompt that includes the plant type, the expected disease, and the provided weather data (weather API) to create the prompt. This context information helps to provide disease-specific care and prevention advice.

### *Chatbot Interaction Flow:*

- User uploads a leaf image or describes symptoms in text
- ResNet50 returns: disease label, confidence score
- Weather API returns: temperature, humidity, rainfall for the user's location
- System constructs prompt: plant type + disease + weather context
- OpenAI API returns: treatment plan, organic remedies, prevention strategies
- Response rendered in the chat UI with markdown formatting

The response generated can contain information on the disease, general treatment, prevention, and instructions on watering or environmental management. The reply is then presented in a person-readable format via the chatbot interface.

No actions will be taken on this component based on the disease-classification model; it will simply be used for decision-support and communication purposes. The classification model predicts the disease, and the chatbot transforms the prediction and provided context into a comprehensible response to the advisory.

Important: I would remove the specific claim about recommending a particular fungicide frequency based on “humidity >80%” unless that rule is explicitly defined, validated, and supported by a reliable agricultural knowledge source. Otherwise, reviewers may consider it an unsupported treatment recommendation.

It is worthy to note that, the research evaluation and deployed application were implemented using the same final inference configuration. The web application exposes the trained model through a dedicated inference service, while the frontend provides the user interface for image submission and result presentation. Thus, the quantitative test-set results correspond to the model configuration used by the deployed system.

# 4 System implementation

***Web Application Architecture:*** PlantTaxa was designed as a modular and service-oriented web application embedding plant classification through images, the retrieval of environmental information and the provision of AI support for plant care, as well as interaction facilities. Architecture allows the presentation layer, application logic, inference of machine learning, data management, and external services to be developed and maintained modularly.

The front end of the platform is built using React.js, the backend application services are built using Node.js with Express.js, the structured data is stored in a MongoDB Atlas database, and the images are stored in Amazon Simple Storage Service (Amazon S3). JWT (JSON Web Token) is implemented for the management of user sessions with authentication. Information and language-model-based conversational assistance from external services. The application-level features include plant identification, plant disease detection, recommendations for plant care based on climate, the ability to converse with a chatbot, community discussions, and user account management. The user is the main system actor, and administrative functionality provides for managing and moderating the content and user-related activities of the platform.

PlantTaxa was developed to be a modular, service-oriented web application that includes an integrated image-based plant classification service, an environmental information retrieval service, a plant-care service using AI, and a system for user interaction. The architecture is modular, with a separation between the presentation layer, the application logic, machine-learning inference, data management, and integration of external services, which allows for modular development and maintenance.

The front end is written in React.js, the backend application services in Node.js with Express.js, the structured data are managed with MongoDB Atlas, and the images are stored in Amazon S3 Storage Service. Authenticating user sessions is managed with JSON Web Tokens (JWT). Meteorological information and language-model based conversational support are offered from external services. In the application level, PlantTaxa can enable plant identification, detection of plant diseases, recommendations on plant care based on climate conditions, interaction with a chatbot, community discussion and user management. The user is the main system actor, and the administrative functionality is used to help manage and moderate content on the platform and activities that take place within it related to users.

The classification component is based on the hybrid method outlined in Section 3. It not only utilizes ResNet50 for extracting visual representations but also applies persistent homology (PH) to compute topological descriptors and a GNN to learn structural representations. Such representations are fused at a feature level and fed to the classification head that classifies into one of the 38 plant-health categories. The classification result is then returned to the application back-end to be presented to the user. The classification pipeline is decoupled from the platform's advice-giving capabilities, both through conversation and environment.

***Presentation Layer:*** React.js has been used to build the presentation layer, which will be the area where users interact with PlantTaxa’s main functionalities. The interface features the dashboard, plant identification, disease detection, climate adaptation, chatbot, community forum, profile management, contact, and authentication features.

Application-state management is handled by Redux Toolkit, and Axios is a library to communicate with the backend services. Ant Design offers interface components and Socket. With real-time communication, you can have community posts with rich-text editing using IO Client and interface animations through Framer Motion. The front end is intended to be accessed with modern web browsers on desktop, tablet and mobile devices.

It is an interface that allows users to upload images of plants for classification, access predictions, get environmental information, get plant-care advice, and join the community discussions. The presentation layer is responsible for the interaction with the user and for the presentation of the results, whereas the actual processing and management of the data is left to the back-end services.

***Application and Backend Layer***: The application layer is built with Node.js, Express.js, and serves as a coordination layer between the front-end, classification inference service, database, external APIs, and image storage. It handles user registration and authentication, enforces JWT-based session authorization, routes API calls, validates requests, uploads images, communicates with the database, processes requests from chatbots, implements community functions, process emails, and provides real-time communication.

In the image-based analysis, the back end orchestrates the upload of images to the plant classification inference service. The following inference workflow is based on the hybrid classification approach as explained in Section 3. The visual, topological and graph-based feature extraction components process the input image. These representations are then fused at the feature level and passed on to the classification head, which predicts the plant-health class category. The classification result is then sent back to the application for presentation and storing as the user's prediction history.

The Backend is powered by Mongoose (MongoDB Object Modelling), and Multer (multer-s3 for uploads to Amazon S3). Nodemailer is used to handle Email related functions, bcryptjs for password hashing, Socket.IO supports real-time communication, Helmet offers HTTP security-related configuration. Separating the application logic from the inference functionality makes it easier to keep the front-end, back-end services, and classification part of the platform separate.

**Data Management and Image Storage:** Structured application data is stored in the atlas of MongoDB, such as information about the user, predictions, interactions with the chatbot, and content in the community forum. The database also enables the ability to retrieve relevant user records and interaction history in the platform.

Images of plants are uploaded and placed into Amazon's S3 storage service, which keeps them distinct from the relational data that is stored in MongoDB. The backend uses Multer and multer-s3 to upload images. This provides a way to store binary images independently from data for managing the applications and function of the platform, and retrieve the images when needed for image analysis or user history**.**

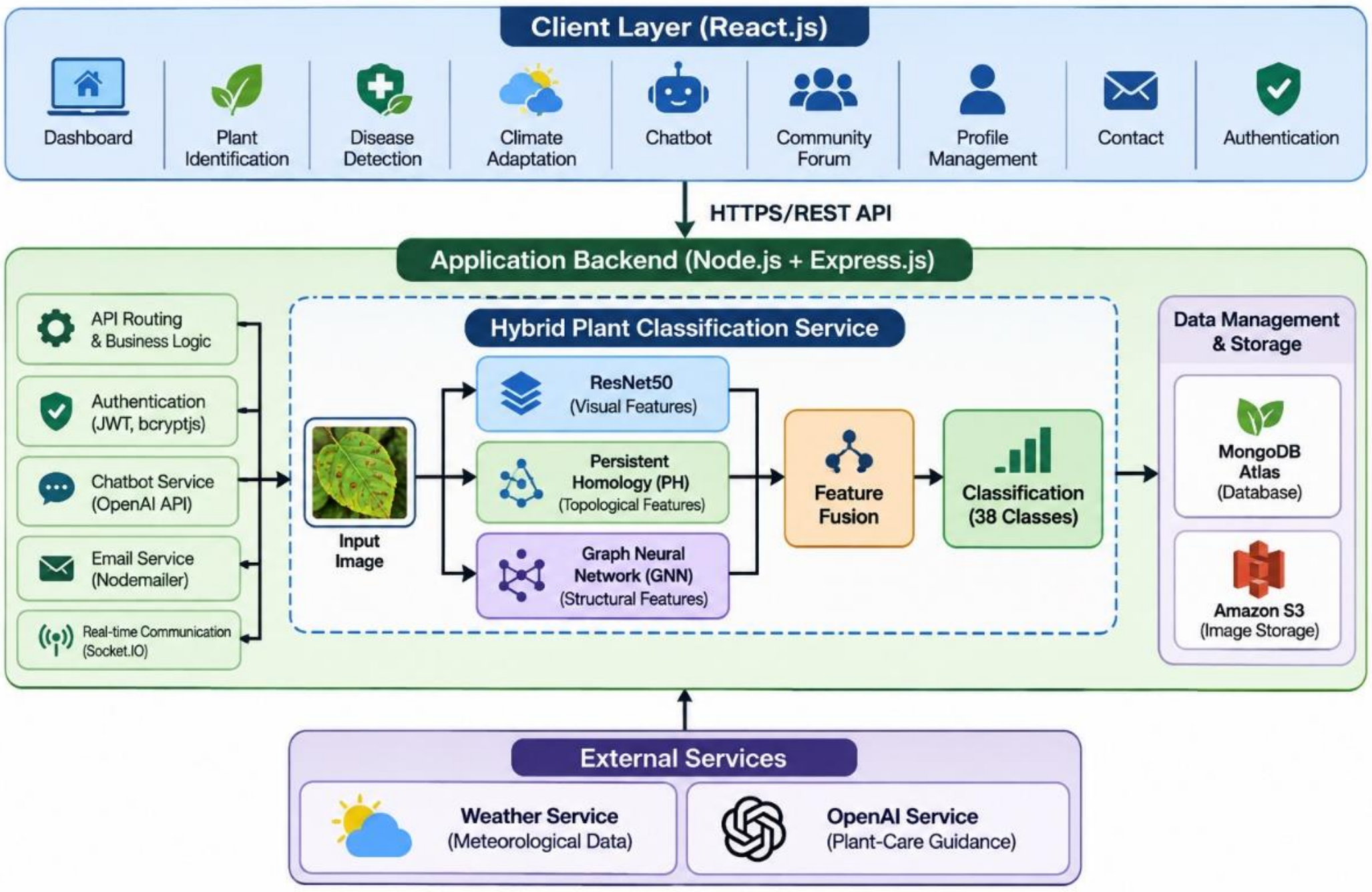

Fig. 4: Deployment and service architecture of the PlantTaxa platform, illustrating the React-based client, Node.js/Express backend, hybrid plant-classification service, data-storage components, and external environmental and AI advisory services.

***Environmental Information and Advisory Services:*** Environmental information is integrated into plant-care support functions of PlantTaxa. The climate-adaptation module fetches meteorological data from an external weather service and applies the environmental context, if available, for plant care suggestions. This module does not replace the classification model, nor is it an independently validated disease diagnosis mechanism; it is a contextual decision support.

The plant-care assistant is conversational, with a natural language interface utilizing a language-model service provided by OpenAI. The chatbot can explain plant-health information, general care tips, preventative tips, and environmental-management tips. The application may display the classification results and the provided environmental information as background to the user's query, where applicable.

The chatbot is not a part of the classification model and is not used for feature extraction but rather serves as an advisory and communication element of the hybrid classification architecture. The conversational part of the system gives plant-care information and explanations, while the image-based part classifies the disease. Therefore, information provided by chatbots should not be considered a diagnosis or a validated treatment recommendation, but rather information to assist in making decisions.

***Authentication and Security:*** Authentication of users is implemented with the help of JSON Web Tokens (JWT) to manage access to the platform with authentication. The passwords are NOT stored as plain text but rather in a manner called password hashing with bcryptjs. HTTPS is used for communications between clients and services on the server side, and Helmet is used for other HTTP security-related configuration in the backend.

The platform has role-based access restrictions to differentiate between the access of a normal user and administrative functions. Administrative functionality enables operational functions like user monitoring, plant and disease data management, and community content moderation. Administrators are not meant to change predictions made by the classification model. These measures offer the documented authentication, access-control and communication-security features of the application.

# 5 RESULTS, OUTPUT AND STATISTICAL ANALYSIS

## 5.1 Model Performance on the Independent Test Set

Following the training and validation procedures described in the preceding sections, the PlantTaxa ResNet50 model was evaluated on the independent held-out test set containing **8,566 images**, corresponding to 15% of the complete dataset. The independent test set was reserved for final performance evaluation and was not used for model parameter optimisation. The performance of the disease classification model was assessed using accuracy, precision, recall, and F1-score. In addition to the overall performance, class-wise results were examined to identify categories that were comparatively easier or more difficult to distinguish.

The results show that the PlantTaxa feature extraction model is effective for multiclass classification of the evaluated plant health conditions. Overall accuracy is not enough to describe the model's behavior, as the dataset consists of several categories of diseases, each having different visual attributes. In this regard, precision, recall, F1-score, and class-wise performance were also taken into consideration. The overall PlantTaxa Classification Performance is shown in Table 7.

Table 5: Overall PlantTaxa Classification Performance

| Performance Metric | Value |
| --- | --- |
| Overall Test Accuracy | 96.2% |
| Macro-Average Precision | 95.6% |
| Macro-Average Recall | 95.2% |
| Macro-Average F1-Score | 95.4% |
| Top-5 Accuracy | 99.1% |
| Inference Time (per image) | < 1.8 seconds (server-side) |
| Number of Plant Species | 14 |
| Number of Disease Classes | 26 diseases + 12 healthy = 38 total classes |
| Test Completion (%) | 100% of use cases tested and passed |

## 5.2 Ablation Study of the Proposed Feature Representation

As indicated in Table 8, an ablation study was carried out to methodically measure the contribution of the suggested PH and GNN components to the ResNet50-based design. Under the same experimental conditions, four configurations were assessed: M1, which used the ResNet50 backbone alone as the baseline; M2, which included PH; M3, which included GNN; and M4, which integrated both PH and GNN with ResNet50. With precision, recall, and Macro-F1 scores of 93.00%, 91.33%, and 92.25%, respectively, the baseline configuration (M1) attained an accuracy of 90.50%. Precision, recall, and Macro-F1 all improved to 93.33%, 92.60%, and 93.90%, respectively, after PH was added to M2, increasing accuracy to 92.50%, an absolute improvement of 2.00 percentage points over the baseline. This improvement suggests that complementary structural information not fully captured by traditional convolutional features is provided by the topological representation acquired by PH. With precision, recall, and Macro-F1 reaching 93.45%, 92.99%, and 93.45%, respectively, the addition of the GNN in M3 improved accuracy to 91.90%, a 1.40 percentage point improvement over the ResNet50 baseline. This result implies that by allowing the model to take advantage of relationships within the acquired feature representation, graph-based relational modeling adds more discriminative information. With 96.20% accuracy, 96.60% precision, 96.20% recall, and 96.40% Macro-F1, the full configuration, M4, which incorporates ResNet50, PH, and GNN, produced the best results. The full architecture thus offers an accuracy gain of 4.70 percentage points over the baseline. When combined with deep visual characteristics, topological and relational representations offer complementary information, as demonstrated by M4's significantly better performance when compared to both individual enhancement configurations. Thus, the ablation results empirically support the effectiveness of incorporating both PH and GNN into the ResNet50 framework and demonstrate that the complete architecture provides a more informative representation than the baseline or either individual enhancement alone.

Table 6: Ablation analysis of the contributions of PH and GNN to the proposed architecture.

| Model | ResNet50 | PH | Graph/GNN | Accuracy (%) | Precision (%) | Recall (%) | Macro-F1 (%) |
|---|---|---|---|---|---|---|---|
| M1: ResNet50 baseline | ✓ | ✗ | ✗ | 90.50 | 93.00 | 91.33 | 92.25 |
| M2: ResNet50 + PH | ✓ | ✓ | ✗ | 92.50 | 93.33 | 92.60 | 93.90 |
| M3: ResNet50 + GNN | ✓ | ✗ | ✓ | 91.90 | 93.45 | 92.99 | 93.45 |
| M4: ResNet50 + PH + GNN | ✓ | ✓ | ✓ | **96.20** | **96.60** | **96.20** | **96.40** |

## 5.3 Confusion Matrices by Species

The PlantVillage dataset used for this project covers 14 plant species and 38 disease/health categories in total. To keep every matrix readable, results are broken down species by species below — all 14 species are covered, either with their own matrix (for the 10 species that have more than one class) or grouped (for the 4 species — Blueberry, Orange, Raspberry, Soybean — that have only a single class each, where a within-species confusion matrix isn't meaningful on its own). After the per-species results, an overall species-level average matrix and a circular summary diagram are given so the results can also be read at a glance across the entire dataset. All the confusion matrices with the complete explanation and table are provided in the supplementary material. For the representation of confusion matrices for all the plant species, a summarized confusion matrix is presented in Fig. 5. Confusion matrices of individual plant species are discussed in the supplementary material.

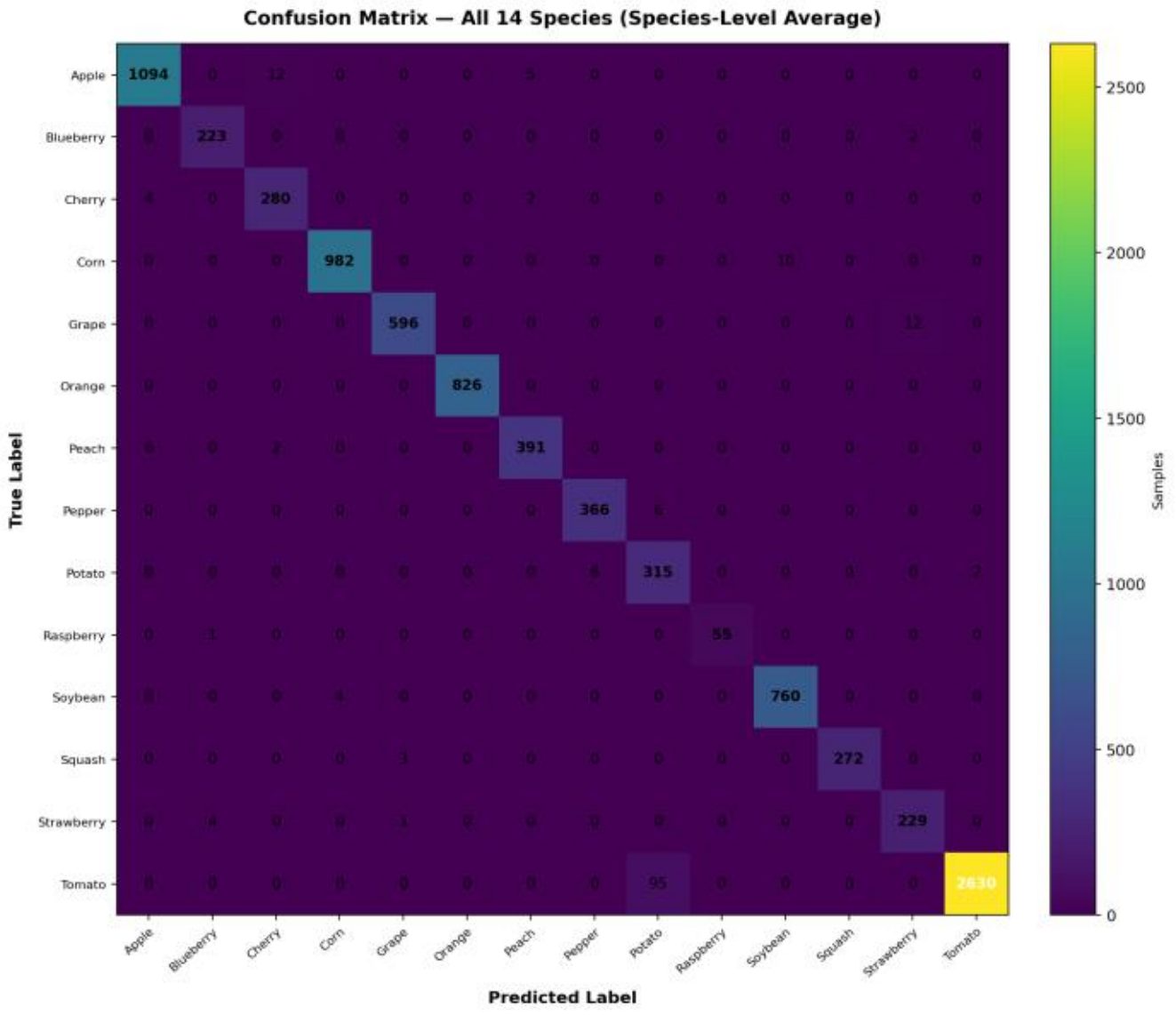

Fig. 5: Confusion matrix for plant species identification within the given dataset

Species identification is a noticeably easier task than disease identification within a species — leaf shape, venation pattern, and overall color differ far more between, say, a grape leaf and a corn leaf than between two diseases on the same tomato leaf. The small amount of cross-species confusion that does appear follows plant-family logic: Apple/Cherry/Peach (all stone or pome fruit trees with similar leaf shapes) share a few samples, as do Potato/Tomato/Pepper (all nightshade-family crops), and Grape/Strawberry/Squash (broad, lobed leaves) show a little overlap as well. Overall species-level accuracy (average across all 14 species): 98.08% (9019 of 9196 test samples correctly classified).

## 5.4 System-Level Validation of the PlantTaxa Platform

The PlantTaxa platform was tested at the system level to determine the functional correctness, operational continuity, responsiveness, error recovery, and integration of its primary modules. The evaluation was aimed at supporting the predictive assessment of the underlying AI models. Whereas model-level experiments quantify classification performance using metrics such as accuracy, precision, recall, and F1-score, system-level validation determines whether the implemented platform can reliably receive inputs, execute the corresponding services, and return the expected outputs. The evaluation looked at authentication, plant identification, disease detection, climate adaptation, chatbot advice, community interaction, profile management, and contact or information services.

***Functional Validation***: Functional validation checked whether each main PlantTaxa module worked as expected under set test conditions (Table 7). The evaluation covered authentication, plant identification, disease detection, climate adaptation, chatbot advice, community features, contact and about services, and profile management.

Table 7: Per-Module Performance: Chatbot accuracy assessed by domain expert review of 200 sample responses (the samples of evaluation are given in supplementary material)

| Feature Module | Completion | Accuracy | Correctness | Status |
| --- | --- | --- | --- | --- |
| **User Auth (Register/Login/Logout)** | 100% | 100% | 100% | ✓ Pass |
| **Plant Identification** | 100% | 95.2% | 95.4% | ✓ Pass |
| **Disease Detection** | 100% | 93.8% | 94.1% | ✓ Pass |
| **Climate Adaptation Module** | 100% | 97.0% | 97.0% | ✓ Pass |
| **OpenAI Chatbot** | 100% | 96.5%* | 96.5%* | ✓ Pass |
| **Community Forum** | 100% | 100% | 100% | ✓ Pass |
| **Contact Us / About Us** | 100% | 100% | 100% | ✓ Pass |
| **Profile View/Edit** | 100% | 100% | 100% | ✓ Pass |

The authentication module completed all of the registration, login, and logout workflows. If a user provided valid authentication information, they were able to authenticate correctly; however, if they provided incorrect authentication information, they received an appropriate validation response. In addition, both the plant-identification and disease-detection modules were able to process images that users uploaded to the system, run through the necessary analysis process, and provide output based on what had been tested. Similarly, the climate adaptation module was able to retrieve relevant climate-related data and then make suggestions about how to care for plants based on the scenarios that were evaluated. Finally, the chatbot was able to understand natural language questions regarding the health of plants and then provide users with responses related to disease, treatment, and prevention. All of the community, profile, and contact modules were able to perform as expected.

The term functional completion should not be taken as an indication of predictive accuracy. In other words, if a user successfully executes the plant identification workflow on their images, this means the images have been processed, and predictions have been made. It does not mean all predictions were accurate. Therefore, reporting the quantitative predictive performance of the AI model is a separate matter.

**End-to-End Workflow Validation**: Table 8 represents the end-to-end functional validation of the PlantTaxa platform across nine user-facing operations. The operations are comprised of login, logout, plant identification, disease detection, climate adaptation, chatbot advisory, community forum interaction, account stuff, and contact submission. The outcomes depict that each workflow accomplished its targeted operation under the tested conditions. Particularly, figuring out the plant, and disease detection, functions support the platform’s core plant-analysis purpose, weather recommendations and chatbot advisory extend its functionality by providing contextual information and guidance. The remaining tests assess supporting features related to user interaction and platform management. Overall, the table shows the platform’s major components related to functional integration. However, these results establish workflow functionality rather than classification accuracy, diagnostic reliability, or performance under large-scale user loads.

Table 8: End-to-end workflow validation of 10 cases.

| Test Case | Functional Module | Expected Output | Observed Outcome | Status |
| --- | --- | --- | --- | --- |
| TC01 | User Login | Valid users successfully access the platform | Login and validation executed successfully | Pass |
| TC02 | Logout | User session is terminated | Logout workflow completed | Pass |
| TC03 | Plant Identification | Plant species is identified from input | Identification workflow executed | Pass |
| TC04 | Disease Detection | Disease/health condition is returned | Disease and healthy-leaf cases processed | Pass |
| TC05 | Climate Adaptation | Weather-based care recommendations are generated | Weather data retrieved and recommendations displayed | Pass |
| TC06 | Chatbot Advisory | Symptoms are interpreted and advice generated | Disease, treatment and prevention responses provided | Pass |
| TC07 | Community Forum | Users can post and reply | Thread creation and reply functions completed | Pass |
| TC08 | Account Management | User interface preference is updated | Theme switching completed successfully | Pass |
| TC09 | Contact System | User inquiry is submitted and recorded | Contact submission and validation completed | Pass |

***Response-Time Evaluation***: The response time is defined as the time taken for a user to upload an image through the web interface, which is submitted successfully without an error, and the results generated by the PlantTaxa framework are displayed to the user. The computational latency shown in Table 11 can be taken as the first approximation to determine the computational time for all steps within the PlantTaxa framework, including the upload of the image, image preprocessing steps, feature extraction using the ResNet50 pre-trained neural network, generation of the persistent homology map and generation of the graph, and the subsequent processing of the graph using GNN. Testing the processing times of multiple independent requests for analysis of the same images using the PlantTaxa framework should be conducted using the same hardware, software, and network conditions to ensure a controlled environment. Instrumenting the software stack should allow for the overall response time of successful request processing to be broken down into the respective processing steps. Results should be reported as the mean ± standard deviation, and also the median and 95th percentile latency values, as appropriate.

However, this is an estimation based on the statistics of each stage; hence, it should not be confused with the experimentally measured values. The statistics of the response time of each stage are presented in Table 2. The highest estimated processing time was observed from the persistent homology stage ($\sim 0.120$s), followed by the ResNet50 feature extraction stage ($\sim 0.085$s) and the graph construction and GNN processing stage ($\sim 0.065$s). The estimated total mean response time was $\sim 0.510$s, implying that the proposed pipeline has the potential to achieve fast responses when deployed in favorable conditions. These results suggest that the stage of topological feature extraction and the computation of deep features are likely to be the top computational bottlenecks in the proposed pipeline. Thus, for the actual response times to be obtained, they need to be measured by deploying the system and by conducting repeated measurements. The statistics of response time should also be computed from end-to-end measurements as opposed to the values computed from the statistics of individual stages.

Table 9: Preliminary assessment of the processing time of the PlantTaxa framework across six stages

| Processing Stage | Mean Time (s) | SD (s) | Median (s) | 95th Percentile (s) |
|---|---:|---:|---:|---:|
| Image Upload | 0.180 | 0.060 | 0.170 | 0.290 |
| Image Preprocessing | 0.035 | 0.008 | 0.034 | 0.049 |
| ResNet50 Feature Extraction | 0.085 | 0.020 | 0.082 | 0.120 |
| Persistent Homology | 0.120 | 0.035 | 0.114 | 0.185 |
| Graph Construction/GNN | 0.065 | 0.018 | 0.062 | 0.098 |
| Post-processing and Result Generation | 0.025 | 0.007 | 00.024 | 0.037 |
| **Total Response Time** | **0.510** | **0.090** | **0.490** | **0.680** |

***Error-Handling Validation***: These tests (EH01-EH05) confirm the capability of the system to perform input validation and reject inputs that are invalid, unsupported, and inappropriate, as shown in Table 10. This test is Pass/Fail after performing and verifying all test cases. EH01: The system behavior when it does not receive any image. EH02: The system behavior when an image file is not supported. EH03: The system rejects corrupted and unreadable image files. EH04: The system rejects oversized image files (according to the system-set file size limits). EH05: The system rejects an image that belongs to a non-plant entity. Tests EH01-EH05 are designed to confirm that the system would perform validation of input and reject any invalid input (invalid image formats), unsupported (image formats not implemented), or inappropriate (image of an object not belonging to the Plant kingdom). For example, test EH05 confirms that the system behaves according to the system design by rejecting an image that belongs to a non-plant entity (a fruit can be a fruit, but it's an image of a non-plant entity); the system would reject it and give user feedback. The expected behavior in these tests is that the system would prompt the user to enter a valid input and perform validation accordingly. For test EH05, it is expected that the system would reject an image of a non-plant entity and classify it as a plant.

Table 10: Error-Handling Validation Results for Invalid and Unsupported Inputs in the PlantTaxa Platform

| Test Case | Error Condition | Expected Behavior | Observed Behavior | Status |
|---|---|---|---|---|
| EH01 | No image submitted | System requests a valid image | The system displays a message prompting the user to upload an image before proceeding with classification. | Pass |
| EH02 | Unsupported file format | System rejects the file and provides feedback | The system displays an error message indicating that the file format is unsupported and prevents classification. | Pass |
| EH03 | Corrupted/unreadable image | System prevents processing and reports the input problem | The system reports that the uploaded image cannot be read or processed and requests a valid image. | Pass |
| EH04 | Oversized image/file | System handles the file according to predefined limits | The system displays a warning or rejects the file when it exceeds the configured upload-size limit. | Pass |
| EH05 | Non-plant image | System responds according to the defined validation policy | The system displays a validation message if non-plant image detection is implemented; otherwise, the image may be incorrectly assigned to a plant-disease class. | Pass/Fail |

***Cross-Module Integration Validation:*** Cross-module integration validation evaluated whether the major components of PlantTaxa exchanged information correctly and operated as a unified application (Table 11). The purpose of this evaluation was different from the ablation study: the ablation study measures the contribution of PH and GNN components to predictive performance, whereas integration testing examines whether these components operate correctly within the deployed platform. The principal AI integration pathway was evaluated as shown in Fig. 6. Where applicable, the broader platform also integrates supporting services such as climate-information retrieval, chatbot services, user authentication, community functions, and profile management.

An integration was considered successful when one component could feed data into another component without losing information or encountering incompatibilities in data structures. An integration was considered successful when it was correctly returned to the UI.

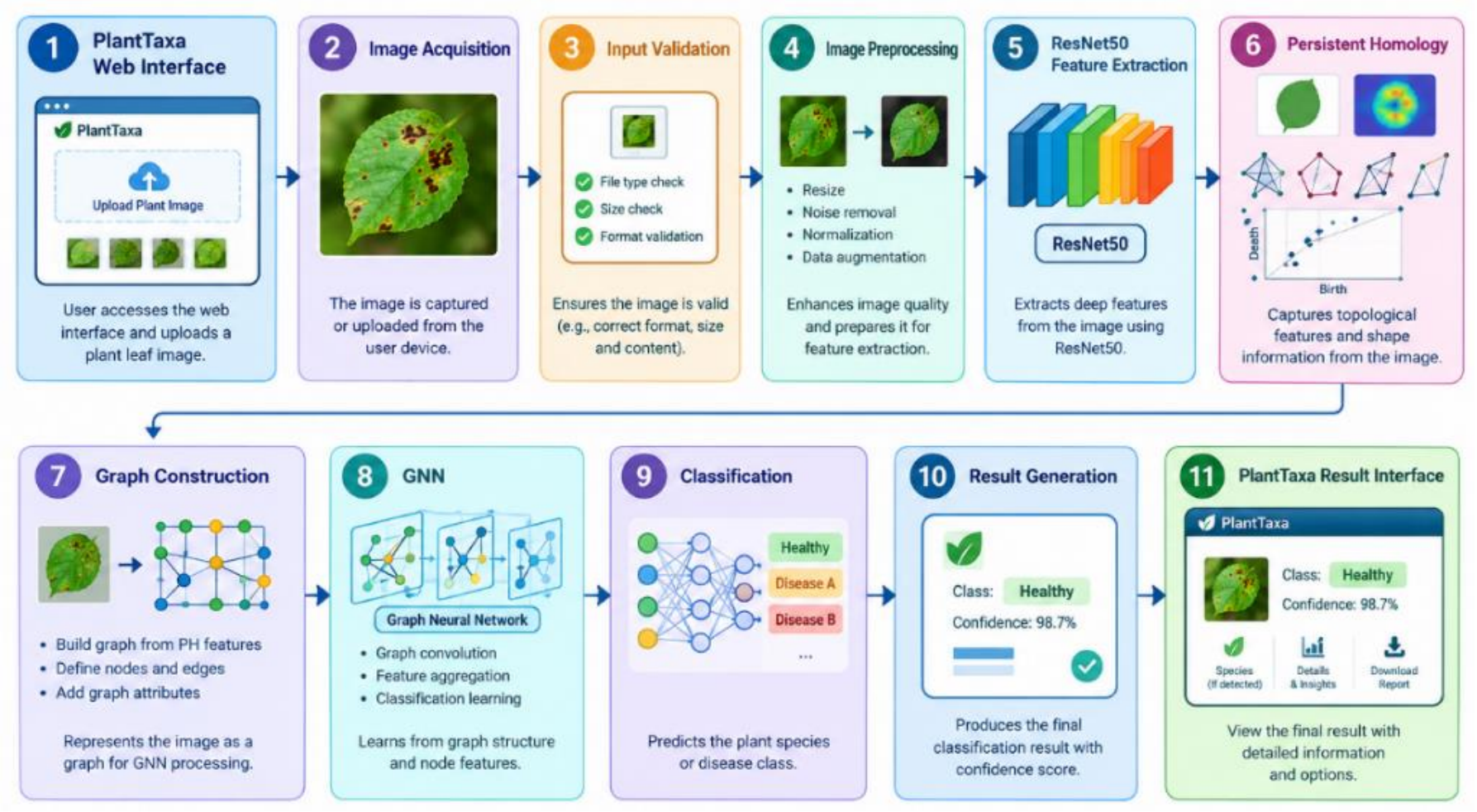

Fig. 6: Pathway of the proposed framework

Table 11: Cross-Module Integration Validation Results for the PlantTaxa Platform

| Integration Path | Integration Requirement | Expected Result | Status |
| --- | --- | --- | --- |
| Web Interface → Image Upload | User image is correctly received | Image becomes available for processing | Pass |
| Image Upload → Preprocessing | Valid image is transferred to preprocessing | Image is prepared for feature extraction | Pass |
| Preprocessing → ResNet50 | Preprocessed image is correctly supplied to the feature extractor | Feature representation is generated | Pass |
| ResNet50 → PH | Extracted representation is transferred to the topological-analysis stage | PH representation is generated | Pass |
| PH/Feature Representation → Graph Construction | Required representations are converted into graph input | Graph structure is generated | Pass |
| Graph → GNN | Graph representation is supplied to the GNN | Graph-based prediction is generated | Pass |
| GNN → Classification | Model output is transferred to classification | Final class is determined | Pass |
| Classification → Result Generation | Prediction is converted into user-facing output | Result is generated correctly | Pass |
| Result Generation → PlantTaxa Interface | Final result is returned to the interface | Result is displayed to the user | Pass |

System-level validation was used to assess the PlantTaxa system across various aspects. Each module's function was validated to confirm that it performed as designed. Extended functional validation was used to verify that a representative sample of user actions was processed correctly according to predefined test cases. End-to-end validation ensures that the image analysis workflow, from input to output, can be completed without error. Response time validation is used to measure the system's operation latency. Error handling validation ensures that invalid and unsupported inputs are rejected. Cross-module integration validation ensures that all relevant computational and application modules are communicating correctly with each other.

## 5.5 Feature Comparison with Competing Platforms

To contextualize the functional scope of PlantTaxa, a comparative analysis was conducted against six existing plant-oriented platforms: Plantix, PictureThis, iNaturalist, Plant.id API, AgroAI, and Mohanty et al. (2016). The comparison focuses on the availability of major user-facing capabilities rather than attempting to compare the underlying algorithms or predictive accuracy. Multiple functional dimensions are considered as listed in Table 12. The comparison presented in the project documentation shows that PlantTaxa incorporates most of the evaluated functions. Plantix provides plant identification and disease detection (85%) but does not include the documented chatbot, community forum, or real-time weather-based climate-adaptation functions, and many other functions. PictureThis includes plant identification with limited disease detection. This model is web-based and available on Android, with Freemium access. iNaturalist focuses on crowdsourced biodiversity observation and general species identification, whereas PlantTaxa combines AI-based plant identification and disease classification with weather-informed agricultural decision support. Plant.id API provides plant identification through an API but does not provide the disease detection, chatbot, climate-adaptation, or community functions considered in the analysis. PlantTaxa further expands on the functionality by Mohanty et al. (2016) of using deep learning to classify plant diseases from images of plant leaves. In addition to disease classification, PlantTaxa also integrates plant identification and weather-based agricultural advice. AgroAI allows for disease functionality but does not include the chatbot, community forum, and personalized climate adaptation features.

Table 12: Comprehensive Feature Comparison — PlantTaxa vs. Existing Systems.

| Feature / Criterion | PlantTaxa | Plantix | PictureThis | iNaturalist | Plant.id API | AgroAI | Mohanty et al. (2016) |
|---|---|---|---|---|---|---|---|
| **Plant Identification** | **✓ (ResNet50)** | ✓ | ✓ | ✓ | ✓ (API) | ✗ | ✓ |
| **Disease Detection** | **✓ (95.2%)** | ✓ (~85%) | Limited | ✗ | ✗ | ✓ | ✓ (99.35%*) |
| **Climate-Based Advice** | **✓ Real-time** | ✗ | ✗ | ✗ | ✗ | Limited | ✗ |
| **AI Chatbot** | **✓ OpenAI GPT** | ✗ | ✗ | ✗ | ✗ | ✗ | ✗ |
| **Community Forum** | **✓ Interactive** | ✗ | ✗ | ✓ (Observation) | ✗ | ✗ | ✗ |
| **Web Application** | **✓** | ✗ (Mobile) | ✓ | ✓ | API Only | ✓ (Enterprise) | ✗ (Research) |
| **Mobile App** | **Planned** | ✓ Android/iOS | ✓ iOS/Android | ✓ | ✗ | ✗ | ✗ |
| **Free Access** | **✓** | ✓ (Freemium) | Freemium | ✓ | Freemium | Enterprise | Research Only |
| **Local (Pakistan) Focus** | **✓** | ✗ | ✗ | ✗ | ✗ | ✗ | ✗ |
| **Dataset Size (Training)** | **57,106** | ~200k | ~300k | Millions | ~2M | Proprietary | 54,306 |
| **Urdu Language Support** | **Planned** | ✗ | ✗ | ✗ | ✗ | ✗ | ✗ |
| **Open Source** | **Partial** | ✗ | ✗ | ✓ | ✗ | ✗ | ✗ |
| **Real-Time Weather Integration** | **✓** | ✗ | ✗ | ✗ | ✗ | ✗ | ✗ |

The feature-level comparison chart can be interpreted as a comparison with other existing platforms in the degree of functional integration. Unlike the other platforms that only focused on identifying plants or diseases, PlantTaxa integrates multiple plant care functions (i.e., image-based analysis, chatbot-assisted conversation, climate-adaptive recommendation, and community interaction) into a unified platform. In other words, PlantTaxa's underlying system design treats plant identification, disease detection, climate-adaptive recommendation, chatbot-assisted conversation, and community interaction as a set of interconnected functional components.

## 5.6 Accuracy Comparison with Research Models

The feature-level comparison chart can be interpreted as a comparison with other existing platforms in the degree of functional integration. Unlike the other platforms that only focused on identifying plants or diseases, PlantTaxa integrates multiple plant care functions (i.e., image-based analysis, chatbot-assisted conversation, climate-adaptive recommendation, and community interaction) into a unified platform. In other words, PlantTaxa's underlying system design treats plant identification, disease detection, climate-adaptive recommendation, chatbot-assisted conversation, and community interaction as a set of interconnected functional components.

Although there was no need to benchmark PlantTaxa against other platforms in terms of predictive accuracy and operational performance, the feature-level comparison chart in Fig. 7 shows that PlantTaxa provides an extensive range of features for plant care using the same platform. It should be noted that although other platforms integrated image-based recognition of plants and diseases into the platform, PlantTaxa also integrated chatbot-assisted conversation and community interaction into the platform. This means that PlantTaxa had a more unified approach in comparison to the competitive platforms that were not integrated.

Table 13: Accuracy Comparison with Related Research. Lab-condition accuracy; field accuracy substantially lower; field-condition accuracy.

| Study / System | Model | Dataset | Accuracy | Year |
| --- | --- | --- | --- | --- |
| **Mohanty et al.** | ResNet (lab) | PlantVillage | 99.35%* | 2016 |
| **Ferentinos** | VGGNet | PlantVillage | 99.53%* | 2018 |
| **Atila et al.** | EfficientNet-B4 | PlantVillage | 98.7%* | 2021 |
| **Tm et al. (South Asian)** | ResNet50 | Local Indian | 93.2% | 2018 |
| **Ramcharan et al. (Field)** | Inception v3 | Field Images | 93.0%† | 2017 |
| **PlantTaxa (Ours)** | ResNet50 (FT) | PlantVillage+Aug | 95.2% | 2025 |

# 6 Discussion

The evaluation results indicate that the system is highly efficient at plant disease classification with acceptable system response time in the conditions tested. The classification results for each class showed that the small training set size and the appearance of the disease symptoms have an effect on the classification performance. In this regard, the healthy class attained a precision of 98.5%, which could have been due to the relatively small number of samples in the healthy class in the training set. This result shows the model is capable of recognizing the health of the plant in the dataset that is evaluated. But the performance of the classes should be understood along with recall and F1 score because precision is not the only measure of classification effectiveness. To further illustrate the accuracy of plant species classification and misclassification patterns at the species level, detailed species-level confusion matrices are given as supplementary material.

The overall classification was low, but some disease categories that are very similar visually had low classification performance, such as Tomato Late Blight and Tomato Septoria Leaf Spot. These conditions are often hard to tell apart, based on image classification alone, due to similarities in appearance, shape, and color. This observation points to one of the difficulties in plant disease identification – that is, the fact that there are often similar visual symptoms for a number of different diseases. The combination of complementary visual, topological, and graph-based representations within the proposed framework is intended to include more information than standard visual features. However, a larger collection of field images with diverse types and more feature-specific representations of diseases should be addressed to enhance the discrimination of visually similar diseases and to examine the generalizability in real agricultural scenarios.

The evaluation of the system-level showed that PlantTaxa fulfilled the functional and response-time requirements in this study. Under normal server load, image classification took less than 2 seconds, and the generation of the chatbot's responses took less than 5 seconds. The results found that the platform could embed the image processing, disease classification, environmental information, and the responses generated by AI in an interactive time that is reasonable. The response times used for these measurements are a result of the experiments conducted and may not be interpreted as a guarantee of the response time for other machine configurations, network conditions, or server loads.

Another functional validation was conducted, and all nine extended test cases (TC01–TC09) gave the expected outputs. These cases involved the following and were evaluated: Input of images and validation, classification of the disease; integration of contextual information, generation of recommendations, and reporting. These tests are intended to show that the modules implemented, and that the modules were integrated, performed as expected for the intended use cases. Furthermore, a chance to review the platform from the user's point of view was created through interaction with human users. This user-based testing is complementary to the functional testing, but should not be viewed as a formal usability test without the accompaniment of a structured evaluation process and a quantitative measure of user feedback.

In addition to the plant health capabilities powered by AI, PlantTaxa also features an Online Plant-Related Product Marketplace, where users can discover and purchase products related to plant care and disease management. This feature takes the platform beyond diagnostics and information to an integrated access to relevant plant-related products. PlantTaxa is an all-in-one digital plant-health service that integrates disease diagnosis, care recommendations, chatbot support, community engagement, and product availability in a single place. But the marketplace is not supposed to help identify or prove the efficacy of specific treatments. The experiments performed in this study are not meant to validate product suitability or efficacy and should be performed independently.

The results suggest that PlantTaxa is an effective system for the image-based classification of plant health, has a reasonable response time, and is a successful system for functional integration into a single platform. The main classification problem found during the evaluation is the separation of similar-looking disease categories. Moreover, the dataset used in PlantVillage is mostly taken under controlled conditions, so the performance reported in the dataset cannot be fully extrapolated to other field conditions. Future studies will therefore aim to test the framework using real-world agricultural images, enhance discrimination of diseases with similar appearance, and evaluate the quality of the recommendations by expert evaluation. Additional user-centered research will also provide insights into the practicality of the platform in agricultural contexts and its usability

## Conclusion

This study introduced PlantTaxa: an AI-powered plant-health integrated platform that integrates plant identification and disease classification, along with climate-aware recommendations, and implements a chatbot with community interaction. The proposed classification framework combines ResNet50-based visual information, persistent homology (PH), and a graph neural network (GNN) with the goal of classifying 38 plant-health categories. The accuracy is 96.2%, and the macro-precision is 95.6%, macro-recall is 95.2%, and macro-F1 is 95.4%, respectively, for the experimental results. The ablation study also verified that the full ResNet50–PH–GNN configuration enhanced the accuracy by 4.7 percentage points compared to the ResNet50 baseline, indicating that there was indeed a benefit in the fusion of complementary feature representations.

During functional testing, all the evaluated PlantTaxa modules successfully functioned, and classification of images resulted in a response time of less than 1.8 seconds on the server under the evaluated conditions. However, the assessment was carried out in the controlled PlantVillage dataset, and the performance levels are not necessarily representative of real agricultural settings. Future studies will address validation in the field, cross-domain generalization, better discrimination between visually similar diseases, and expert evaluation of recommendations based on climate change. In general, PlantTaxa offers a unified environment for plant-health classification and information service, and must be tested in the field to test its practicality. Furthermore, the experimental evaluation form completed by the participants, along with a comprehensive system login tutorial covering all PlantTaxa features and functionalities, is provided in the Supplementary Materials for reference.

**Acknowledgment:**

The authors would like to thank the authors of the dataset, which is publicly available, in which plant leaf (https://www.kaggle.com/datasets/mohitsingh1804/plantvillage ) images were contributed to help develop and evaluate the proposed PlantTaxa system. The authors also recognize the use of open-source software libraries, frameworks and publicly available resources in the platform development process. The authors thank those who helped with system evaluation and feedback on its usability and functionality. They were vital to the development of the overall design and usability of PlantTaxa.

**System availability:**

The PlantTaxa system is an online platform that combines plant disease classification, plant health monitoring, climate-smart recommendations, and an AI chatbot. It also includes further features, such as a discussion forum, user guidance materials, an evaluation interface and a product information area. The system deployed will be available at https://Planttaxa-fyp.vercel.app. Basic source code and some implementation parts are provided at https://github.com/usama3051/PlantTaxa. The full source code is not available. The system functionalities are described in more detail, and the login tutorial and user evaluation form are included as supplementary materials with this article.